\documentclass[11pt]{article}

\PassOptionsToPackage{dvipsnames}{xcolor}

\usepackage[preprint]{acl}

\usepackage{times}
\usepackage{latexsym}

\usepackage[T1]{fontenc}
\usepackage[utf8]{inputenc}
\usepackage{microtype}
\usepackage{inconsolata}
\usepackage{graphicx}

\usepackage{amsmath}
\usepackage{amsfonts}
\usepackage{mathtools}
\usepackage{booktabs}
\usepackage{stfloats} %
\usepackage{multirow}
\usepackage{subcaption}
\usepackage{import}
\usepackage{lipsum}
\usepackage[linesnumbered, boxed]{algorithm2e}
\usepackage{makecell}
\usepackage{amssymb}
\usepackage{blindtext}
\usepackage{url}
\usepackage{tabularray}
\usepackage{tcolorbox}
\usepackage{spverbatim}
\usepackage{xcolor}
\usepackage{fontawesome5}
\usepackage{fancyvrb}
\usepackage{fvextra}
\usepackage{array}
\usepackage[flushmargin]{footmisc}
\usepackage{todonotes}
\usepackage{enumitem}


\title{On Confidence Estimation in Knowledge-Based \\Visual Question Answering}

\newcommand{\corremail}{davisjnh@amazon.co.uk}
\author{
 \textbf{Jan Strich}\textsuperscript{\dag}\thanks{Work done during an internship at Amazon.},
 \textbf{Christopher Davis}\textsuperscript{\ddag},
 \textbf{Rexhina Blloshmi}\textsuperscript{\ddag},
 \textbf{Momchil Hardalov}\textsuperscript{\ddag},
\\
 \textbf{Bill Byrne}\textsuperscript{\ddag,\S},
 \textbf{Gonzalo Iglesias}\textsuperscript{\ddag}
\\
 \textsuperscript{\dag}University of Hamburg,
 \textsuperscript{\ddag}Amazon AGI,
 \textsuperscript{\S}University of Cambridge
\\
 \small{\textbf{Correspondence:} \corremail}
}

\begin{document}
\maketitle

\begin{abstract}
Vision-language models (VLMs) are increasingly deployed in user-facing applications such as smart glasses, museum guides, and educational tools. While these systems retrieve from external knowledge bases in an attempt to ground their responses, they can still confidently generate incorrect information. This remains a key challenge for visual question answering (VQA) systems, as untruthful responses can spread misinformation and erode user trust.
We introduce \textbf{Dual}, a lightweight MLP-based confidence estimator trained on a frozen VLM's hidden states and grounded in \emph{both} the image and the retrieved text. During training the probe sees each input with the image blacked out and with the retrieved context removed or modified.
Across three VLMs and three KB-VQA datasets, Dual is significantly better calibrated than state-of-the-art models, on both in-domain and out-of-domain, and has the lowest calibration error from oracle context to no context. In a simulated serve-or-deflect policy, Dual provides the best trade-off between answering and abstaining: setting a single fixed threshold enables a VLM to abstain from answering questions most likely to be wrong.
\end{abstract}

\section{Introduction}\label{sec:introduction}

Smart portable devices are evolving rapidly, becoming both more capable and increasingly multimodal. Advances in vision-language models (VLMs) have enabled applications such as smart-glass assistants~\citep{2025_Wang_CRAGMMMultimodal,2026_Jiang_SUPERGLASSESBenchmarkinga}, museum guides~\citep{2023_Becattini_VISCOUNTHLargeScale}, and educational tools~\citep{2025_Huynh_VisualQuestion}. However, VLMs may confidently state false or uncertain information, even when given the correct context~\citep{2024_Groot_OverconfidenceKey, 2025_Xuan_SeeingBelieving, 2026_Moratelli_BenchmarkingDeflection}.
This poses a key challenge for visual question answering (VQA) systems, as untruthful answers can spread misinformation and erode user trust~\cite{2024_Zhou_RelyingUnreliable, 2024_Kim_ImNot}.

\begin{figure}[t]
    \centering
    \includegraphics[width=0.8\columnwidth]{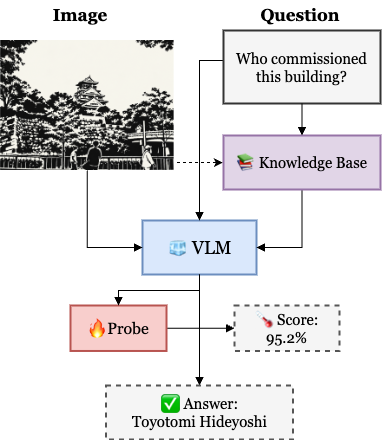}
    \caption[overview]{Confidence estimation in the Knowledge-Based Visual Question Answering (KB-VQA) task.}
    \label{fig:overview}
\end{figure}

We focus on knowledge-based visual question answering (KB-VQA), where the model grounds its answers in knowledge retrieved from a document store. However, even state-of-the-art (SOTA) retrieval systems are imperfect, often returning a mix of relevant and irrelevant information with no guarantee that it suffices to answer the question. Recent systems reach only 32--45\% truthfulness on CRAG-MM~\citep{2025_Wang_CRAGMMMultimodal}, showing that they still struggle with noisy evidence. Instead of giving a wrong answer, VQA systems should abstain when uncertain (e.g.,~``I don't know'' or ``I don't have enough information to answer this question''). This requires a reliable estimate of the model's confidence~\citep{2024_Geng_SurveyConfidence} (see Figure~\ref{fig:overview}).

Prior work focuses mostly on the textual modality, showing that confidence estimates can be derived from a number of sources in the inference process, e.g.,~extracting confidence through a verbalised score~\citep{2025_Xuan_SeeingBelieving}, using the response log-probabilities~\cite{2017_Guo_CalibrationModerna}, or training lightweight probes using a model's hidden states~\cite{2023_Azaria_InternalState}.
Only recently, \citet[BICR]{2026_Khanmohammadi_GroundedGuessing} introduced a contrastive probing approach for VQA that extracts hidden states twice, once with the real image and once with the image blacked out.

In this work, we introduce \emph{Dual}---a lightweight MLP-based confidence estimator built on top of the model's hidden states. Dual extends BICR to KB-VQA by incorporating both visual information and retrieved passages into the probe's training.
Specifically, during training the probe sees each $\langle$question, image, context$\rangle$ triplet under four different views of the input: the full example, the image blacked out, a random retrieved and an empty context.
The contrasts between views aims to train the probe to lower its confidence when one evidence source is missing.
At inference, the entire multimodal input is scored, without any need to augment the inputs.

\begin{table*}[t]
\centering
\resizebox{\textwidth}{!}{%
\begin{tabular}{lccccccccc}
\toprule
\multirow{2}{*}{\textbf{Approach}} &
\multirow{2}{*}{\textbf{Task}} &
\multirow{2}{*}{\textbf{\makecell{Hidden\\States}}} &
\multirow{2}{*}{\textbf{Subviews}} &
\multirow{2}{*}{\textbf{Logprobs}} &
\multirow{2}{*}{\textbf{\makecell{Post-\\Answer}}} &
\multirow{2}{*}{\textbf{Trainable}} &
\multicolumn{2}{c}{\textbf{Forward Passes}} \\
\cmidrule(lr){8-9}
& & & & & & & \textbf{Test} & \textbf{Train} \\
\midrule
Sequence-Likelihood~\cite{2017_Guo_CalibrationModerna} & QA & \textcolor{Mahogany}{\faTimes} & \textcolor{Mahogany}{\faTimes} & \textcolor{Green}{\checkmark} & \textcolor{Green}{\checkmark} & \textcolor{Mahogany}{\faTimes} & 1 & -- \\
Temp-Scaling~\cite{2017_Guo_CalibrationModerna} & QA & \textcolor{Mahogany}{\faTimes} & \textcolor{Mahogany}{\faTimes} & \textcolor{Green}{\checkmark} & \textcolor{Green}{\checkmark} & \textcolor{Green}{\checkmark} & 1 & 1 \\
P(True)~\cite{2022_Kadavath_LanguageModels} & QA & \textcolor{Mahogany}{\faTimes} & \textcolor{Mahogany}{\faTimes} & \textcolor{Mahogany}{\faTimes} & \textcolor{Green}{\checkmark} & \textcolor{Mahogany}{\faTimes} & 2 & -- \\
Self-Probing~\cite{2024_Xiong_CanLlms} & QA & \textcolor{Mahogany}{\faTimes} & \textcolor{Mahogany}{\faTimes} & \textcolor{Mahogany}{\faTimes} & \textcolor{Green}{\checkmark} & \textcolor{Mahogany}{\faTimes} & 2 & -- \\
\midrule
\multicolumn{9}{l}{\textit{Separate trained probe}} \\
P(I Know)~\cite{2022_Kadavath_LanguageModels} & QA & \textcolor{Green}{\checkmark} & \textcolor{Mahogany}{\faTimes} & \textcolor{Mahogany}{\faTimes} & \textcolor{Mahogany}{\faTimes} & \textcolor{Green}{\checkmark} & 1 & 1 \\
SAPLMA~\cite{2023_Azaria_InternalState} & QA & \textcolor{Green}{\checkmark} & \textcolor{Mahogany}{\faTimes} & \textcolor{Mahogany}{\faTimes} & \textcolor{Green}{\checkmark} & \textcolor{Green}{\checkmark} & 1 & 1 \\
LARS~\cite{2025_Yaldiz_NotDesign} & QA & \textcolor{Mahogany}{\faTimes} & \textcolor{Mahogany}{\faTimes} & \textcolor{Green}{\checkmark} & \textcolor{Green}{\checkmark} & \textcolor{Green}{\checkmark} & 1\,\small{(+1)} & 1 \\
HARMONY~\cite{2025_Mushtaq_HARMONYHidden} & VQA & \textcolor{Green}{\checkmark} & \textcolor{Mahogany}{\faTimes} & \textcolor{Green}{\checkmark} & \textcolor{Green}{\checkmark} & \textcolor{Green}{\checkmark} & 1 & 1 \\
LeMUQ~\cite{2026_Binz_UncertaintyQuantification} & KB-VQA & \textcolor{Mahogany}{\faTimes} & \textcolor{Green}{\checkmark} & \textcolor{Green}{\checkmark} & \textcolor{Green}{\checkmark} & \textcolor{Green}{\checkmark} & 4\,\small{(+1)} & 4 \\
BICR~\cite{2026_Khanmohammadi_GroundedGuessing} & VQA & \textcolor{Green}{\checkmark} & \textcolor{Green}{\checkmark} & \textcolor{Mahogany}{\faTimes} & \textcolor{Mahogany}{\faTimes} & \textcolor{Green}{\checkmark} & 1 & 2 \\
\midrule
\textbf{Dual (ours, $\S$\ref{sec:dual_method})} & KB-VQA & \textcolor{Green}{\checkmark} & \textcolor{Green}{\checkmark} & \textcolor{Mahogany}{\faTimes} & \textcolor{Mahogany}{\faTimes} & \textcolor{Green}{\checkmark} & 1 & 4 \\
\textbf{Dual-Post (ours, $\S$\ref{sec:prism_results}, \emph{Dual variants})} & KB-VQA & \textcolor{Green}{\checkmark} & \textcolor{Green}{\checkmark} & \textcolor{Mahogany}{\faTimes} & \textcolor{Green}{\checkmark} & \textcolor{Green}{\checkmark} & 1 & 4 \\
\textbf{Dual-Post-log (ours, $\S$\ref{sec:prism_results}, \emph{Dual variants})} & KB-VQA & \textcolor{Green}{\checkmark} & \textcolor{Green}{\checkmark} & \textcolor{Green}{\checkmark} & \textcolor{Green}{\checkmark} & \textcolor{Green}{\checkmark} & 1 & 4 \\
\bottomrule
\end{tabular}
 }
\caption{\textbf{Comparison of confidence methods for VLMs.} Columns: uses hidden states; uses several input views (Subviews); uses token log-probabilities; reads the generated answer (Post-Answer); has a learned component (Trainable); VLM forward passes at test/train time.}
\label{tab:approach_comparison}
\end{table*}

We evaluate \emph{Dual} both in-domain and out-of-domain (OOD) using three open-weight VLMs of different sizes and from different model families, measuring the following characteristics of the estimator: (\emph{i})~\emph{discrimination}---whether it separates correct from incorrect answers; (\emph{ii})~\emph{calibration}---whether its values align with how often answers are actually correct; (\emph{iii})~\emph{retrieval robustness}---since retrieval quality varies at inference, whether the confidence signal stays calibrated independently of the retriever's quality; and
(\emph{iv})~\emph{efficiency}---since confidence is computed on every query, whether it adds as little inference cost as possible. 
\\
Our contributions are as follows:

\begin{itemize}[nosep, leftmargin=*]
\item We propose \emph{Dual}, a probe-based confidence estimator trained on contrastive views that remove the image or corrupt the retrieved context. It is the first confidence estimator grounded in both evidence sources, and it scores a KB-VQA sample \textit{before} the answer is generated, adding only a single MLP pass at inference time.
\item We run a comprehensive evaluation against seven confidence-estimation baselines, using three VLMs from different model families.
\item We find that Dual is the best-calibrated method with the highest mean AUROC in-domain, and stays well calibrated across retrieval settings, achieving the lowest ECE in each.
\item In a deployable serve-or-deflect policy, where a KB-VQA assistant refuses the questions it is most likely to answer wrongly, Dual is Pareto-optimal under real retrieval, outperforming all alternatives at every threshold.
\end{itemize}

\section{Related Work}

\paragraph{KB-VQA.}
We organise prior work by the three confidence signal sources as presented in Table~\ref{tab:approach_comparison}.
Standard VQA benchmarks~\cite{2019_Goyal_MakingVQA, 2019_Hudson_GQANew} test perception over the image alone, whereas KB-VQA needs external knowledge~\cite{2026_Deng_ComprehensiveSurvey}. OK-VQA, A-OKVQA, and FVQA add commonsense or world knowledge to a generic scene~\cite{2019_Marino_OKVQAVisual, 2022_Schwenk_AOKVQABenchmark,
2018_Wang_FVQAFactBased}.  
Information-seeking benchmarks such as InfoSeek~\cite{2023_Chen_CanPretrained}, Encyclopedic-VQA~\cite{2023_Mensink_EncyclopedicVQA}, and ViQuAE~\cite{2022_Lerner_ViQuAEDataset} ask for fine-grained facts about a named entity, and LiveVQA~\cite{2025_Fu_LiveVQALive} extends this to knowledge too recent to be in the model's weights.
State-of-the-art systems therefore pair a frontier VLM~\cite{2025_Wang_InternVL35Advancing, 2026_GemmaTeam_Gemma4,
2026_QwenTeam_Qwen36PlusReal} with a multimodal retriever~\cite{2025_Faysse_ColPaliEfficient}, yet even industrial pipelines reach only 32--45\% truthfulness on CRAG-MM~\cite{2025_Wang_CRAGMMMultimodal}.

\paragraph{Confidence from log-prob distributions.}
The output log-probs provide the most direct uncertainty signal, but modern VLMs are poorly calibrated~\cite{2017_Guo_CalibrationModerna, 2024_Geng_SurveyConfidence, 2025_Xuan_SeeingBelieving}. Prompt-based estimators add a second pass to verify (P(True)~\cite{2022_Kadavath_LanguageModels}) or rate (self-probing~\cite{2024_Xiong_CanLlms}) the answer, temperature scaling rescales logits with one parameter~\cite{2017_Guo_CalibrationModerna}, and semantic entropy measures dispersion over generations~\cite{2023_Kuhn_SemanticUncertainty}. Going beyond fixed transformations, LARS~\cite{2025_Yaldiz_NotDesign} and
LeMUQ~\cite{2026_Binz_UncertaintyQuantification} train a separate RoBERTa on the log-probs to predict confidence. LeMUQ reads the token distribution under input ablations, at the cost of four forward passes per answer.

\begin{figure*}[t]
    \centering
    \includegraphics[width=0.93\textwidth]{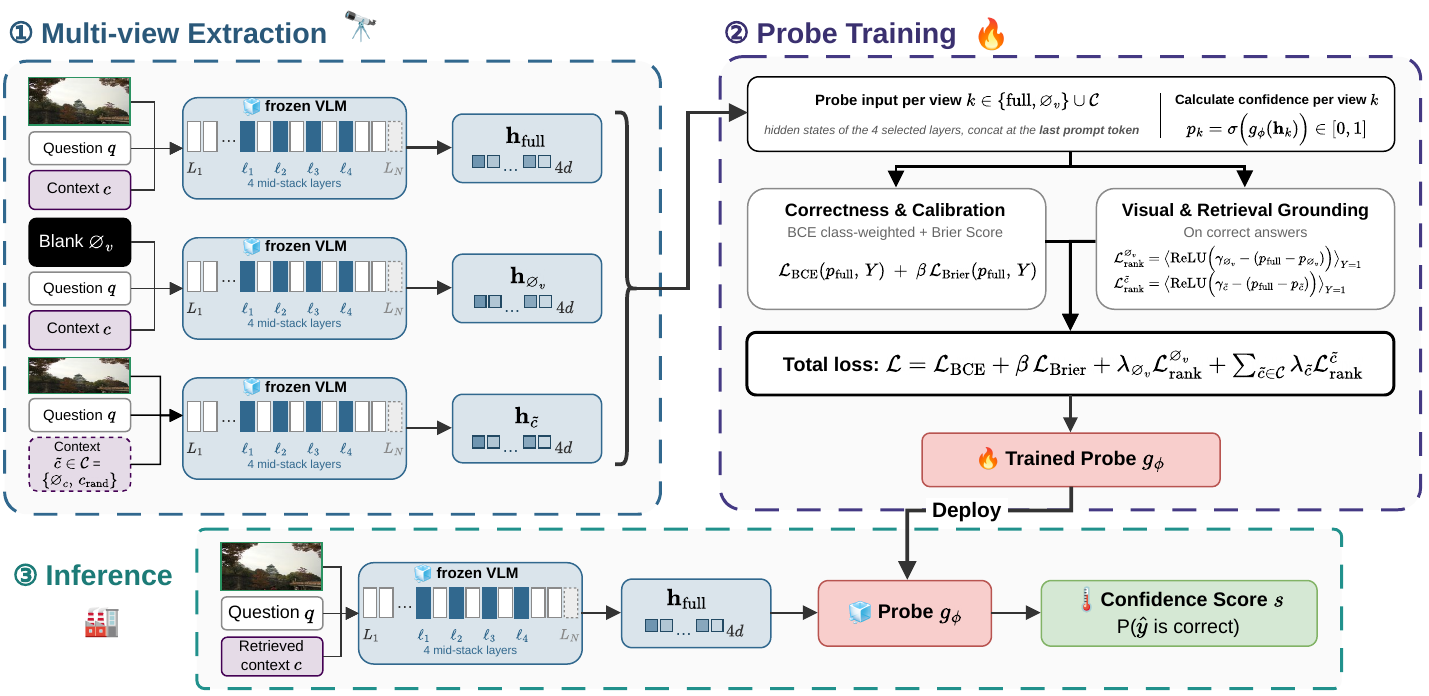}
    \caption[Dual-Grounding probe overview]{\textbf{Overview of Dual.} (1) The frozen VLM runs once per view $k$ (full, black image $\varnothing_v$, and each modified context $\tilde{c}\in\mathcal{C}$) and gives mid-stack hidden states $\mathbf{h}_k$; the full view also gives the answer $\hat{y}$ and its label $Y$. (2) A shared MLP maps each view to $p_k=\sigma(g_\phi(\mathbf{h}_k))$, trained to be correct and calibrated on the full view and to lose confidence when evidence is removed. (3) At inference only the full view is scored: $s=p_{\mathrm{full}}$.}
    \label{fig:train}
\end{figure*}

\paragraph{Confidence from hidden-state probes.}
Recent work also found a rich confidence signal in probes on hidden states that predict correctness before (P(I Know)~\cite{2022_Kadavath_LanguageModels}) or after (SAPLMA~\cite{2023_Azaria_InternalState}) the answer, and later variants contrast layers~\cite{2024_Beigi_InternalInspectorI2}, approximate semantic entropy~\cite{2025_Kossen_SemanticEntropy}, or read perturbation stability~\cite{2025_Khanmohammadi_CalibratingLLM}. 
On text QA, trained hidden-state probes proved the most reliable factual-confidence estimators, though requiring weight access and supervision~\cite{2024_Mahaut_FactualConfidence}, while query-level uncertainty reads self-evaluations across layers and tokens to gauge answerability before generation~\cite{2026_Chen_QueryLevelUncertainty}.
For VLMs, HARMONY fuses hidden states with output features~\cite{2025_Mushtaq_HARMONYHidden}, and BICR contrasts the real image against a black one~\cite{2026_Khanmohammadi_GroundedGuessing}.

\section{Method}
\label{sec:dual_method}

\subsection{Problem Setup}\label{sec:problem_setup}
Given a 3-tuple $x=(v,q,c)$ of image $v$, question $q$, and retrieved context $c$ 
the VLM produces an answer $\hat{y}$. 
The answer correctness is the binary outcome $Y=\mathbf{1}[\,y^{*}\sqsubseteq\hat{y}\,]$, where $y^{*}$ denotes the gold answer 
and $\sqsubseteq$ checks whether $y^{*}$ appears as whole words in the
normalised prediction $\hat{y}$ (soft match, Appendix~\ref{app:baselines_metrics}).
A confidence estimator $s(x,\hat{y})\in[0,1]$ estimates the confidence that $\hat{y}$ is correct without access to $y^*$.
For a serve-or-deflect system that answers only when $s(x, \hat{y}) \geq \tau$, where $\tau$ is the threshold, \textit{discrimination} determines which answers clear the threshold, while \textit{calibration} makes the threshold meaningful.

\subsection{Dual-Grounding Confidence Probe}
\label{sec:dual_grounding_probe}
Figure~\ref{fig:train} shows an overview of our proposed confidence estimation method, \emph{Dual}. More precisely, we train a confidence probe using
four views of the input, which are combined in a composite training loss.
At inference time, we use the trained probe to calculate the confidence score for the entire multimodal grounded input.
\paragraph{Multi-view Extraction.} To ground the confidence in both evidence sources, during training, we form \emph{contrastive views} for each training instance $x=(v,q,c)$. Each view keeps the question $q$ fixed and modifies either the image $v$ or the retrieved context $c$. We pass each view through the target VLM, take the hidden states of the last prompt token at four \emph{mid-stack} layers (at fixed relative depths), and concatenate them into $\mathbf{h}_k\in\mathbb{R}^{4d}$ for view $k$, where $d$ is the VLM's hidden size.\footnote{We hypothesise that mid-stack layers carry the correctness signal, whereas the final layer, trained for next-token prediction, has partly collapsed toward the output vocabulary (see Appendix~\ref{app:views_repr}).}
\begin{align}
\mathbf{h}_{\mathrm{full}}    &= \mathrm{VLM}(v,\,q,\,c), \\
\mathbf{h}_{\varnothing_v} &= \mathrm{VLM}(\varnothing_v,\,q,\,c), \\
\mathbf{h}_{\tilde{c}} &= \mathrm{VLM}(v,\,q,\,\tilde{c}), \quad \tilde{c}\in\mathcal{C},
\end{align}\noindent
where $\varnothing_v$ is a black image and each $\tilde{c}$ in the set $\mathcal{C}\subseteq\{\varnothing_c,\,c_{\mathrm{rand}},\,c_{\mathrm{hard}}\}$ is a modified context that mimics the failure modes of a real retriever: removed entirely ($\varnothing_c$), replaced by random ($c_{\mathrm{rand}}$) or hard-negative ($c_{\mathrm{hard}}$) passages (see Appendix~\ref{app:dual}).

\paragraph{Probe Training.}\label{par:probe_training}
In the KB-VQA task, both the image and the context are needed to answer the question.
We therefore train a probe that jointly learns to produce calibrated confidence estimates and to leverage grounding during training. Our probe is a single MLP-based model $g_\phi\colon\mathbb{R}^{4d}\to\mathbb{R}$ that is using $\mathcal{C}=\{\varnothing_c,\,c_{\mathrm{rand}}\}$, so each training instance has four views (full, black image, empty context, random context).
A confidence score is obtained by applying a sigmoid, giving $p_k=\sigma(g_\phi(\mathbf{h}_k)) \in [0,1]$ for every view $k\in\{\mathrm{full},\varnothing_v\}\cup\mathcal{C}$.

To reflect the usage of both modalities, we build on BICR~\cite{2026_Khanmohammadi_GroundedGuessing}, which has shown superior performance on VQA.
Inspired by their contrast against a black image, we add one ranking term per modified context $\tilde{c}\in\mathcal{C}$:
\begin{equation}
\resizebox{0.86\linewidth}{!}{$\displaystyle\medmuskip=2mu\thickmuskip=3mu
\mathcal{L} = \underbrace{\mathcal{L}_{\mathrm{BCE}} + \beta\mathcal{L}_{\mathrm{Brier}} + \lambda_{\varnothing_v}\mathcal{L}^{\varnothing_v}_{\mathrm{rank}}}_{\text{BICR}} + \underbrace{\textstyle\sum_{\tilde{c}\in\mathcal{C}}\lambda_{\tilde{c}}\mathcal{L}^{\tilde{c}}_{\mathrm{rank}}}_{\text{retrieval grounding}}$}.
\label{eq:probe_total_loss}
\end{equation}

\emph{Correctness} and \emph{calibration} act on the full view only.\footnote{We obtain the training label $Y$ by letting the model answer from the full view ($\hat{y}$): $Y{=}1$ if the gold answer appears in its answer ($y^{*}\sqsubseteq\hat{y}$), and $0$ otherwise.}
A class-weighted binary cross-entropy $\mathcal{L}_{\mathrm{BCE}}(p_{\mathrm{full}},Y)$ supplies the correctness signal,
and a Brier term $\mathcal{L}_{\mathrm{Brier}}(p_{\mathrm{full}},Y)$ pushes $p_{\mathrm{full}}$ toward calibrated values.\footnote{See the full formulas in Eq.~\eqref{eq:probe_bce} and Eq.~\eqref{eq:probe_brier} in Appendix~\ref{app:training}.} For the visual ranking term $\mathcal{L}^{\varnothing_v}_{\mathrm{rank}}$, we follow the ablation study of BICR and use a black image as the contrastive signal.
Extending this idea to the context, we use two contrastive settings for $\mathcal{L}^{\tilde{c}}_{\mathrm{rank}}$.
We use the most distant signal by providing no context at all ($\varnothing_c$) and  a random context to isolate the effect of relevance ($c_{\mathrm{rand}}$),
\begin{equation}
\mathcal{L}^{k}_{\mathrm{rank}} = \bigl\langle\, \mathrm{ReLU}\bigl(\gamma_k-(p_{\mathrm{full}}-p_{k})\bigr)\bigr\rangle_{Y=1},
\label{eq:probe_rank}
\end{equation}
for $k\in\{\varnothing_v\}\cup\mathcal{C}$, where $\langle\cdot\rangle_{Y=1}$ is the mean over the correct training answers and $\gamma_k$ is a margin.
Each term asks that removing or replacing one evidence source lowers the confidence by at least $\gamma_k$.
We provide further details in Appendix~\ref{app:training}.

We also ablate using hard negative ($c_{\mathrm{hard}}$) in training, following ~\citet{2021_Robinson_ContrastiveLearning} and combining all context permutations (Appendix~\ref{app:ablations}).

\paragraph{Inference.}
At test time only the full view with all modalities present is used. The VLM generates $\hat{y}$ in one pass, and the frozen probe reads $\mathbf{h}_{\mathrm{full}}$ from that pass to predict the confidence $s=p_{\mathrm{full}}$.

\section{Experimental Setup}\label{sec:evaluation}

\begin{table}[t]
\centering
\footnotesize
\setlength{\tabcolsep}{2.5pt}
\resizebox{\columnwidth}{!}{%
\begin{tabular}{@{}l l cc cc@{}}
\toprule
& & \multicolumn{2}{c}{\textbf{Questions}} & \multicolumn{2}{c}{\textbf{KB}} \\
\cmidrule(lr){3-4}\cmidrule(lr){5-6}
\textbf{Dataset} & \textbf{Role} & Train/Val & Eval & Articles & Chunks \\
\midrule
InfoSeek & in-domain & 15k/5k & 1{,}200 & 15.7k & 27.7k \\
E-VQA & in-domain, OOD & 15k/1k & 1{,}200 & 15.6k & 54.8k \\
ViQuAE & OOD & -- & 1{,}172 & 15.9k & 43.5k \\
\bottomrule
\end{tabular}}
\caption{\textbf{Datasets.} Train/Val: probe training samples. Chunks: 2000-character units. ViQuAE is OOD only (InfoSeek-trained probes, zero-shot). Sizes in Table~\ref{tab:data_sizes}.}
\label{tab:data}
\vspace{-0.5em}
\end{table}

To evaluate the models against the four key characteristics --- discrimination, calibration, retrieval robustness, and efficiency (see $\S$\ref{sec:introduction})---we design the following experiments:
(\emph{i})~we evaluate all methods against measures of discrimination and calibration, using multimodal retrieval and on both in-domain and OOD datasets ($\S$\ref{sec:eval_main});
(\emph{ii})~we vary the retrieved context and evaluate two multimodal retrievers, to verify the confidence signals are robust across different retrieval quality ($\S$\ref{sec:eval_retrieval});
(\emph{iii})~we show the trained probes can be used within serve-or-deflect policies ($\S$\ref{sec:eval_deflection});
(\emph{iv})~we ablate the effects of the contrastive views and of the layers the probe reads to better understand what drives \emph{Dual} ($\S$\ref{sec:prism_results}).

\begin{table*}[t!]
\centering
\footnotesize
\setlength{\tabcolsep}{4pt}
\resizebox{\textwidth}{!}{%
\small
\begin{tabular}{l cc | cc cc cc}
\toprule
& \multicolumn{2}{c}{\textbf{Overall Mean}} & \multicolumn{2}{c}{\textbf{Qwen3.6 35B}} & \multicolumn{2}{c}{\textbf{Gemma 4 26B}} & \multicolumn{2}{c}{\textbf{InternVL3.5 38B}} \\
\cmidrule(lr){2-3}\cmidrule(lr){4-5}\cmidrule(lr){6-7}\cmidrule(lr){8-9}
& \textbf{InfoSeek} & \textbf{E-VQA} & \textbf{InfoSeek} & \textbf{E-VQA} & \textbf{InfoSeek} & \textbf{E-VQA} & \textbf{InfoSeek} & \textbf{E-VQA} \\
\midrule
& \multicolumn{8}{c}{\scriptsize\itshape Model / Retrieval Performance} \\
\midrule
\textit{Task acc.\ (\%)} & \textit{32.6} & \textit{33.3} & \textit{35.9} & \textit{34.1} & \textit{31.0} & \textit{33.2} & \textit{30.9} & \textit{32.6} \\
\textit{MRR@5 (Jina-v4)} & \textit{48.2} & \textit{35.7} & \textit{48.2} & \textit{35.7} & \textit{48.2} & \textit{35.7} & \textit{48.2} & \textit{35.7} \\
\midrule
& \multicolumn{8}{c}{\scriptsize\itshape AUROC$\uparrow$ / ECE$\downarrow$} \\
\midrule
Seq-Lik. & 72.4 / 53.6 & 72.2 / 50.2 & 75.1 / 48.9 & 73.8 / 47.2 & 76.9 / 60.8 & 77.4 / 58.8 & 65.3 / 51.1 & 65.5 / 44.6 \\
Temp-Scaling & 72.4 / 23.8 & 72.2 / 17.3 & 75.1 / 26.8 & 73.8 / 21.2 & 76.9 / 18.3 & 77.4 / 12.7 & 65.3 / 26.2 & 65.5 / 18.0 \\
P(True) & 58.1 / 32.9 & 55.1 / 32.6 & 59.0 / 33.3 & 55.4 / 33.1 & 47.0 / 33.5 & 47.1 / 32.2 & 68.4 / 32.0 & 62.9 / 32.4 \\
Self-Probing & 59.6 / 45.4 & 53.2 / 41.6 & 65.9 / 42.5 & 58.1 / 39.5 & 47.8 / 57.7 & 41.0 / 54.1 & 65.1 / 36.2 & 60.5 / 31.2 \\
\midrule
LARS & 76.8 / 24.3 & 78.5 / 16.5 & 72.8 / 28.1 & 69.7 / 18.8 & \underline{86.0} / 15.2 & 88.5 / 7.8 & 71.5 / 29.7 & 77.3 / 22.7 \\
LeMUQ & 76.2 / 26.3 & 79.5 / 19.3 & 72.0 / 30.0 & 70.6 / 26.1 & 85.4 / 16.0 & 88.6 / 9.6 & 71.2 / 33.0 & 79.3 / 22.1 \\
BICR & \underline{79.0} / \underline{12.7} & \underline{85.7} / \underline{8.9} & \underline{76.4} / \underline{9.8} & \underline{81.4} / \underline{11.4} & 85.7 / \textbf{7.0} & \underline{91.0} / \textbf{6.4} & \textbf{74.9} / \underline{21.3} & \underline{84.8} / \textbf{8.8} \\
\midrule
\textbf{Dual (ours)} & \textbf{80.2} / \textbf{7.8}$^{*}$ & \textbf{87.7}$^{*}$ / \textbf{8.1} & \textbf{80.2}$^{*}$ / \textbf{3.6}$^{*}$ & \textbf{84.8}$^{*}$ / \textbf{6.1}$^{*}$ & \textbf{87.1} / \underline{7.5} & \textbf{91.2} / \underline{7.6} & \underline{73.3} / \textbf{12.4}$^{*}$ & \textbf{87.0}$^{*}$ / \underline{10.6} \\
 
\bottomrule
\end{tabular}
}
\caption{\textbf{In-domain results under Jina-v4 retrieval} (AUROC$\uparrow$/ECE$\downarrow$). Probes are trained and tested on the same dataset. \textit{Italic}: task accuracy and MRR@5. \textbf{Bold}/\underline{underline}: best/second best. $^{*}$: Dual significantly better than the best baseline (DeLong for AUROC, bootstrap for ECE; Bonferroni, $p<0.05$).}
\label{tab:main_q36}
\end{table*}

\paragraph{Models.}
We evaluate three open-weight VLMs from different model families: \textbf{Qwen3.6-35B-A3B}~\cite[MoE, 3B active]{2026_QwenTeam_Qwen36PlusReal}, \textbf{gemma-4-26B-A4B-it}~\cite[MoE, 4B active]{2026_GemmaTeam_Gemma4}, and \textbf{InternVL3.5-38B}~\cite[dense]{2025_Wang_InternVL35Advancing}.

\paragraph{Datasets and Retrieval.}
We use three knowledge-based VQA datasets (Table~\ref{tab:data}): \textbf{InfoSeek}~\cite{2023_Chen_CanPretrained} (Wikipedia entities of many types), \textbf{Encyclopedic-VQA (E-VQA)}~\cite{2023_Mensink_EncyclopedicVQA} (fine-grained entities and landmarks), and \textbf{ViQuAE}~\cite{2022_Lerner_ViQuAEDataset} (people and places named through the image). Evaluation and probe training sets are separate fixed samples (Table~\ref{tab:data_sizes}), and Appendix~\ref{app:evaldata} shows examples (Figure~\ref{fig:dataset_examples}). We use E-VQA in-domain for probe training and OOD for the InfoSeek-trained probes. 

Each evaluation set has its own KB of about 15.7k Wikipedia articles (its gold articles plus 15k random ones, simulating a mid-size collection), cut into 2k-character chunks. Jina-v4~\cite{2025_Gunther_JinaEmbeddingsV4Universal} (queried with the image and the question) or ColPali~\cite{2025_Faysse_ColPaliEfficient} (queried with the image only) returns the top-5 chunks (Appendix~\ref{app:retrieval_setup}). 

\paragraph{Probe Training.}
By default, the confidence methods from Table~\ref{tab:approach_comparison} are trained using each dataset's train and validation split, and use oracle context (Table~\ref{tab:data}).
\textbf{Dual} denotes our MLP probe trained with four contrastive views ($\S$~\ref{sec:dual_grounding_probe}) using hidden states from four mid-stack layers at the last input prompt token.
For the OOD evaluation, the InfoSeek-trained probes are applied to ViQuAE and E-VQA. For more details, see Appendix~\ref{app:training}.

\paragraph{Confidence Estimation Baselines.}
\begin{itemize}[nosep, leftmargin=*]
\item \textit{Sequence-Likelihood (Seq-Lik.)}~\cite{2017_Guo_CalibrationModerna}: the geometric-mean token log-probability of the answer, normalised by length.
\item \textit{Temp-Scaling}~\cite{2017_Guo_CalibrationModerna}: same likelihood rescaled with a temperature $T$ fitted on the validation set.
\item \textit{P(True)}~\cite{2022_Kadavath_LanguageModels}: prompts the model to self-verify its answer in a second pass.
\item \textit{Self-Probing}~\cite{2024_Xiong_CanLlms}: elicits a verbalised confidence score in a follow-up prompt.
\end{itemize}
\begin{itemize}[nosep, leftmargin=*]
\item \textit{LARS}~\cite{2025_Yaldiz_NotDesign}: RoBERTa~\cite{2019_Liu_RoBERTaRobustly} model trained on the answer log-probabilities.
\item \textit{LeMUQ}~\cite{2026_Binz_UncertaintyQuantification}: extends LARS by training and evaluating on log-probs obtained under four input configurations (full input, without image, without context, and without both).
\item \textit{BICR}~\cite{2026_Khanmohammadi_GroundedGuessing}: trained on hidden states contrasted against a black image.
\end{itemize}
Further details on all baselines are in Appendix~\ref{app:baselines_metrics}.

\paragraph{Metrics.}
To measure task accuracy, we use a soft match against the gold answer. To quantify retrieval quality, we use Mean Reciprocal Rank over the top-5 retrieved chunks (MRR@5). Appendix~\ref{app:baselines_metrics} gives more details.
We use AUROC~($\uparrow$, Eq.~\eqref{eq:auroc})---the probability that a correct answer scores higher than an incorrect one---to measure
discrimination, and ECE~($\downarrow$, $M{=}10$ equal-width bins, Eq.~\eqref{eq:ece})---the mean absolute gap between bin confidence and observed accuracy---to measure calibration.\footnote{For reference, bootstrapped 95\% CIs at $n{=}1200$ are ${\approx}\pm3$\,pt for AUROC and ${\approx}\pm2$\,pt for ECE. The significance tests are described in Appendix~\ref{app:baselines_metrics}.}

We also care if a score is useful for deciding when to abstain: refusing the least confident queries first should remove errors first. The prediction rejection ratio~\citep[PRR,~$\uparrow$]{2021_Malinin_UncertaintyEstimation} measures how close a score comes to that ideal:
\begin{equation}
\mathrm{PRR}=\frac{\mathrm{AR}_{\mathrm{rand}}-\mathrm{AR}_{s}}{\mathrm{AR}_{\mathrm{rand}}-\mathrm{AR}_{\mathrm{orc}}},
\label{eq:prr}
\end{equation}
where $\mathrm{AR}$ is the area under the error-vs.-fraction-answered curve: $\mathrm{AR}_s$ for the score $s$, $\mathrm{AR}_{\mathrm{rand}}$ for random refusal, and $\mathrm{AR}_{\mathrm{orc}}$ for an oracle score that refuses all errors first.

\section{Experimental Results}\label{sec:results}

\begin{table}[t!]
\centering
\footnotesize
\setlength{\tabcolsep}{5pt}
\resizebox{\columnwidth}{!}{%
\begin{tabular}{l c | c c c}
\toprule
& \makecell{\textbf{Overall}\\\textbf{Mean}} & \makecell{\textbf{Qwen3.6}\\\textbf{35B}} & \makecell{\textbf{Gemma 4}\\\textbf{26B}} & \makecell{\textbf{InternVL3.5}\\\textbf{38B}} \\
\midrule
& \multicolumn{4}{c}{\scriptsize\itshape Model / Retrieval Performance} \\
\midrule
\textit{Task acc.\ (\%)} & \textit{47.5} & \textit{49.5} & \textit{45.8} & \textit{47.2} \\
\textit{MRR@5 (Jina-v4)} & \textit{48.6} & \textit{48.6} & \textit{48.6} & \textit{48.6} \\
\midrule
& \multicolumn{4}{c}{\scriptsize\itshape AUROC$\uparrow$ / ECE$\downarrow$} \\
\midrule
Seq-Lik. & \textbf{75.2} / 39.6 & \textbf{77.6} / 36.6 & \underline{79.3} / 48.0 & 68.8 / 34.2 \\
Temp-Scaling & \textbf{75.2} / 14.4 & \textbf{77.6} / 15.9 & \underline{79.3} / 14.9 & 68.8 / \underline{12.6} \\
P(True) & 60.2 / 32.5 & 58.7 / 28.6 & 49.3 / 43.3 & \textbf{72.4} / 25.6 \\
Self-Probing & 60.5 / 32.8 & 63.7 / 30.6 & 48.8 / 42.8 & 69.1 / 25.1 \\
\midrule
LARS & 61.8 / 20.9 & 54.7 / 25.2 & 74.3 / 14.0 & 56.3 / 23.4 \\
LeMUQ & 61.1 / 24.9 & 53.5 / 31.1 & 73.3 / 15.5 & 56.4 / 28.1 \\
BICR & 73.5 / \underline{13.7} & \underline{75.3} / \underline{9.7} & 79.1 / \underline{11.5} & 66.1 / 20.0 \\
\midrule
\textbf{Dual (ours)} & \underline{75.1} / \textbf{9.5}$^{*}$ & 75.1 / \textbf{5.1}$^{*}$ & \textbf{79.7} / \textbf{10.9} & \underline{70.4} / \textbf{12.4} \\
 
\bottomrule
\end{tabular}
}
\caption{\textbf{Zero-shot OOD results under Jina-v4 retrieval.} Size-weighted mean over ViQuAE and E-VQA, scored by the InfoSeek-trained probes.}
\label{tab:main_q36_ood}
\end{table}

\subsection{Discrimination and Calibration}\label{sec:eval_main}

In this section, we compare the discrimination and calibration of \emph{Dual} against state-of-the-art approaches, both in- and out-of-domain.\footnote{All experiments in $\S$\ref{sec:eval_main} use the Jina-v4 multimodal retriever. Results per model and dataset are in Appendix~\ref{app:full_results}.}

Table~\ref{tab:main_q36} shows model performance on two in-domain datasets (InfoSeek and E-VQA). Averaged over the three models, Dual has the best AUROC and ECE on both sets, with an AUROC of $80.2$ on InfoSeek and $87.7$ on E-VQA and an ECE of $7.8$ and $8.1$\, respectively.
We ran significance tests showing that Dual's gains over the strongest baseline (BICR) are significant ($p<0.05$) for AUROC on E-VQA and for ECE on InfoSeek.
Per model, the AUROC gain on E-VQA is significant for Qwen3.6 and InternVL3.5, and the ECE gain holds mostly for Qwen3.6.

Next, we compare how well the approaches generalise (Table~\ref{tab:main_q36_ood}). We train the probes on InfoSeek and apply them zero-shot to two OOD sets (ViQuAE and E-VQA). Here, Dual again has the lowest ECE ($4.2$ points below BICR, significant), and its AUROC is on par with BICR. Interestingly, Seq-Lik.\ and Temp-Scaling rank answers well but are poorly calibrated, suggesting that they do not produce calibrated confidence scores.

Finally, we can see that in both settings, the log-prob probes (LARS, LeMUQ) are two to three times worse calibrated than \emph{Dual}, and the verbalised methods lag far behind on AUROC.

\begin{figure*}[t!]
    \centering
    \includegraphics[width=0.95\textwidth]{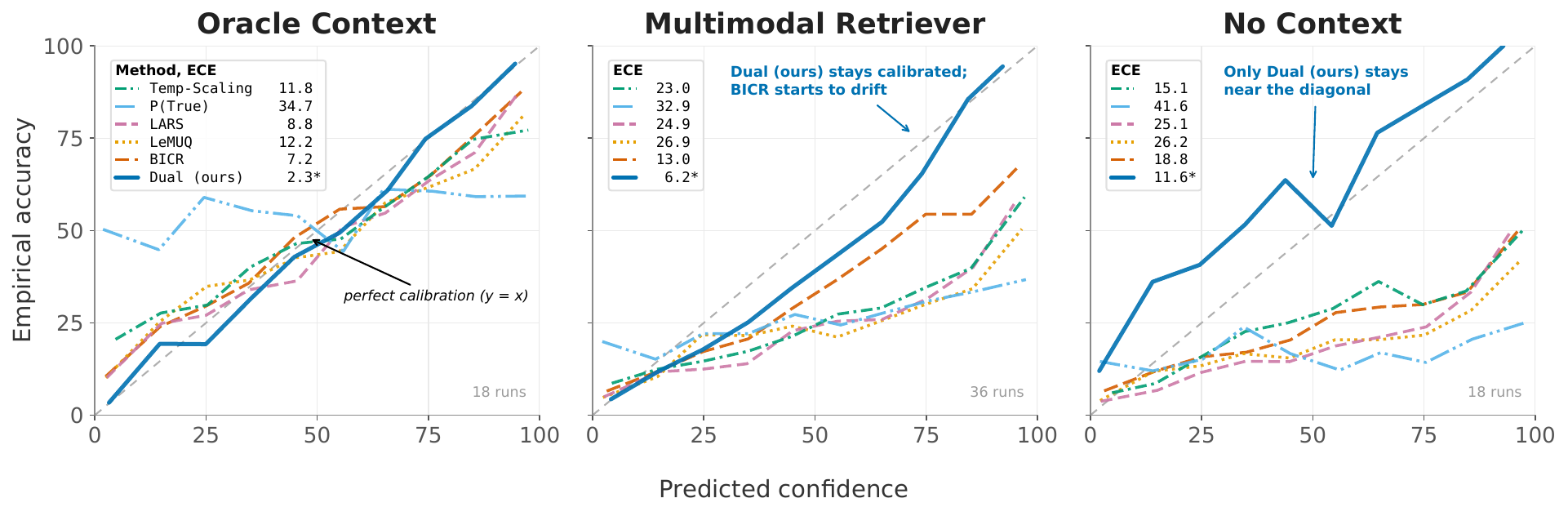}
    \caption{\textbf{Retrieval robustness: calibration on InfoSeek.} Reliability diagrams (10 bins) pooled over the three models; Multimodal Retriever pools Jina-v4 and ColPali. Key: pooled ECE; $^{*}$: Dual significantly below the best baseline (bootstrap, Bonferroni, $p<0.05$). AUROC: Table~\ref{tab:sweep_auroc}; all methods and settings: Appendix~\ref{app:retrieval}.}
    \label{fig:sweep}
\end{figure*}

\subsection{Retrieval Robustness}\label{sec:eval_retrieval}

\begin{table}[t]
\centering
\footnotesize
\setlength{\tabcolsep}{3pt}
\resizebox{0.82\columnwidth}{!}{%
\begin{tabular}{@{}l cccc@{}}
\toprule
\textbf{Method} & \makecell{\textbf{Oracle}\\\textbf{Context}} & \textbf{Jina-v4} & \textbf{ColPali} & \makecell{\textbf{No}\\\textbf{Context}} \\
 & {\tiny AUROC$\uparrow$} & {\tiny AUROC$\uparrow$} & {\tiny AUROC$\uparrow$} & {\tiny AUROC$\uparrow$} \\
\midrule
\multicolumn{5}{c}{\emph{Training-Free Estimators}} \\
\midrule
Seq-L./T.-Scale$^\dagger$ & 73.8 & 72.4 & 72.0 & 75.5 \\
P(True) & 50.7 & 58.1 & 60.4 & 60.0 \\
Self-Probing & 50.0 & 59.6 & 57.1 & 55.8 \\
\midrule
\multicolumn{5}{c}{\emph{Trained Probes}} \\
\midrule
LARS & 82.3 & 76.8 & 77.3 & \textbf{77.7} \\
LeMUQ & 82.0 & 76.2 & 78.0 & 77.6 \\
BICR & 81.9 & 79.0 & 75.9 & 69.9 \\
\midrule
\textbf{Dual (ours)} & \textbf{83.1} & \textbf{80.2} & \textbf{78.7} & 76.0 \\
 
\bottomrule
\end{tabular}}
\caption{\textbf{Retrieval-robustness discrimination}. AUROC$\uparrow$ for Figure~\ref{fig:sweep}. Per-model in Tables~\ref{tab:full_q36} to~\ref{tab:full_internvl}. $^\dagger$Temp-Scaling does not change the ranking.}
\label{tab:sweep_auroc}
\end{table}

Here, we evaluate how robust the estimators are to retrieval quality. We take the probes trained on \emph{InfoSeek} and vary only the input context.
We define three context regimes: (\emph{i})~\emph{oracle context}---only the gold passage, with no distractors; (\emph{ii})~\emph{multimodal retriever}---the top-5 chunks from each of the two multimodal retrievers (Jina-v4 and ColPali); and (\emph{iii})~\emph{no context}---only the image, the question, and the system prompt. All results are averaged per context regime over the three base models.

In terms of discrimination (\emph{AUROC}, Table~\ref{tab:sweep_auroc}), the four trained probes (LARS, LeMUQ, BICR, and Dual) mostly outperform the probe-free methods, yet their differences are small. \emph{Dual} leads with oracle context and with real retrieval, and LARS leads with no context, but there are no significant differences.

\emph{Dual} has the lowest ECE in every setting: $2.3$ with oracle context, $6.2$ averaged over the two real retrievers, and $11.6$ with no context (see Figure~\ref{fig:sweep}). The gap to the strongest baseline (BICR) is significant in all three settings.
BICR is already worse calibrated than Dual with oracle context, and its calibration degrades further once retrieval is imperfect. We attribute this to BICR not being trained to account for the quality of the context, which makes it over-confident when the context is noisy. Meanwhile, LARS and LeMUQ are over-confident everywhere.
Dual's remaining error with no context is different from that of any other baseline. Its mean confidence is $11.5$ points \emph{below} its accuracy, while BICR is $16.5$ points above, suggesting that, without evidence, Dual leans toward refusing rather than toward confident wrong answers. Appendix~\ref{app:qualitative} shows examples where the retriever misses or finds the gold article.

The results also hold with E-VQA-trained probes: Dual is again the best-calibrated estimator in every setting, with its lead over BICR growing as retrieval weakens (see Appendix~\ref{app:retrieval}, Figure~\ref{fig:evqa_robustness}).

\subsection{From Signal to Policy: Safe Deflection}\label{sec:eval_deflection}
\begin{figure*}[t]
\centering
\includegraphics[width=0.95\textwidth]{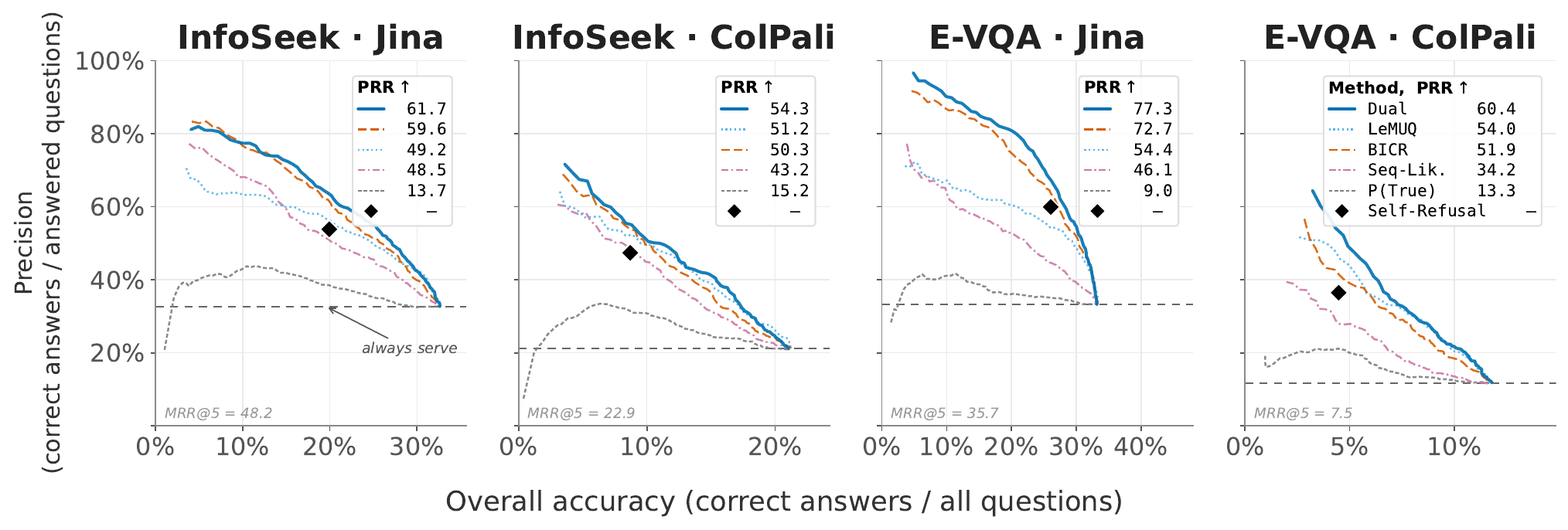}
\caption{
\textbf{Precision of served answers vs.\ overall accuracy} as the least confident queries are refused, mean over the three models. Dashed: always serve precision; $\blacklozenge$: Self-Refusal, the model's own answer-or-refuse decision.
}
\label{fig:deflection}
\end{figure*}

In production, the system decides for each question whether to answer or to deflect. With a good confidence score, deflecting the lowest-scoring questions removes mostly incorrect answers. We test whether \emph{Dual} yields a better policy than the model's own answer-or-refuse decision, which we call \emph{Self-Refusal} ($\blacklozenge$, prompt in Appendix~\ref{app:prompts}).
Using the setup of $\S$\ref{sec:eval_main}, we sweep the deflection threshold and plot the precision of served answers against overall accuracy, averaged over the three models (Figure~\ref{fig:deflection}), summarising each curve by its PRR.

Dual has the highest mean PRR on every dataset and retriever, and it lies above Self-Refusal on every dataset. Its curve stays above every baseline across the full range of thresholds, so the gap holds at any operating point. With Jina-v4, it leads BICR by about $2$ points on InfoSeek and $5$ points on E-VQA, and it is well ahead of the log-prob probes and Seq-Lik.
On E-VQA, Dual is ahead on all three models.
On InfoSeek, Dual leads on Qwen3.6 and Gemma~4, while BICR leads on InternVL3.5.\footnote{Per-model PRR results are shown in Appendix~\ref{app:deflection}.}

With a fixed deflection threshold of $0.5$, \emph{Dual} still outperforms all alternatives (Table~\ref{tab:phi} in Appendix~\ref{app:deflection}), answering more questions correctly with retrieved context and deflecting almost everything when no context is provided, where BICR still serves over 25\% of the questions.

These results clearly show that \emph{Dual} assigns lower scores to answers grounded in wrong or missing passages, which is exactly what its contrastive views encourage. Moreover, \emph{Dual} is well calibrated ($\S$\ref{sec:eval_retrieval}); therefore, we can set a reliable threshold without expensive tuning.

\subsection{Ablations}\label{sec:prism_results}\label{sec:eval_ablations}

\paragraph{\emph{Dual} design.}
Dual adds two design choices on top of BICR: (\emph{i})~which wrong-context views to train against, and (\emph{ii})~which hidden states to read. We ablate both to check that the defaults of $\S$\ref{sec:dual_grounding_probe} are not arbitrary (Appendix~\ref{app:views_repr}).

For the context views (\emph{i}; Table~\ref{tab:views}), removing the context alone already yields a well-grounded probe ($79.4$ AUROC and $11.7$ ECE in-domain). Adding random wrong passages gives the best in-domain AUROC ($80.2$) and OOD ECE ($9.5$), and lowers in-domain ECE to $7.8$. In contrast, every view set with hard negatives is worse calibrated OOD, suggesting that hard negatives hurt transfer.

\begin{table}[t]
\centering
\footnotesize
\setlength{\tabcolsep}{4pt}
\resizebox{\columnwidth}{!}{%
\begin{tabular}{@{}l ccc c@{}}
\toprule
& \multicolumn{3}{c}{\textbf{InfoSeek}} & \textbf{OOD} \\
\cmidrule(lr){2-4}\cmidrule(lr){5-5}
\textbf{Method} & \makecell{\textbf{Oracle}\\\textbf{Context}} & \makecell{\textbf{Multimodal}\\\textbf{Retriever}} & \makecell{\textbf{No}\\\textbf{Context}} & \makecell{\textbf{Multimodal}\\\textbf{(Jina-v4)}} \\
 & {\tiny AUROC$\uparrow$/ECE$\downarrow$} & {\tiny AUROC$\uparrow$/ECE$\downarrow$} & {\tiny AUROC$\uparrow$/ECE$\downarrow$} & {\tiny AUROC$\uparrow$/ECE$\downarrow$} \\
\midrule
\textbf{Dual} & 83.1 / \textbf{2.3} & \textbf{79.5} / \textbf{6.2} & \textbf{76.0} / \textbf{11.6} & \textbf{75.1} / \textbf{9.5} \\
\textbf{Dual-Post} & 85.1 / 3.2 & 78.7 / 8.6 & 73.3 / 15.4 & 74.6 / 13.0 \\
\textbf{Dual-Post-log} & \textbf{86.0} / 2.9 & 77.9 / 11.7 & 73.2 / 13.6 & 74.3 / 17.0 \\
 
\bottomrule
\end{tabular}
}
\caption{\textbf{Dual vs.\ its post-answer variants} (AUROC$\uparrow$/ECE$\downarrow$, mean over the three models). InfoSeek columns as in $\S$\ref{sec:eval_retrieval} (Multimodal Retriever pools Jina-v4 and ColPali, Figure~\ref{fig:sweep}), OOD as in Table~\ref{tab:main_q36_ood}.}
\label{tab:ours}
\end{table}

For the hidden states (\emph{ii}; Table~\ref{tab:repr}), four mid-stack layers beat the final layer on all three models ($83.7$ vs.\ $81.8$ mean AUROC, $3.3$ vs.\ $5.3$ ECE), and reading the last prompt token is essential: mean-pooling drops AUROC to $62.4$. Extra features (answer entropy, cross-pass features, a per-layer ensemble) change AUROC by less than one point, so we keep the simpler mid-stack representation.

\paragraph{\emph{Dual} variants.}
Prior work reports strong discrimination from signals that are only available after the answer is generated, namely the answer's token log-probabilities~\citep{2025_Yaldiz_NotDesign, 2026_Binz_UncertaintyQuantification} and the post-answer hidden state~\citep{2023_Azaria_InternalState}. We test whether these signals improve \emph{Dual} with two variants: \emph{Dual-Post} reads the hidden state at the last \emph{generated} token (instead of the last \emph{prompt} token), and \emph{Dual-Post-log} additionally uses aggregated answer log-probabilities (details in Appendix~\ref{app:prism}).

We compare the two variants with \emph{Dual} in Table~\ref{tab:ours}. In terms of AUROC, all three perform similarly, staying within the ${\approx}\pm3$-point CI in every setting. In terms of calibration, however, both variants are worse whenever the context is not the gold passage: by $2.0$ to $5.5$ ECE under real retrieval and with no context, and by $3.5$ to $7.5$ zero-shot. We hypothesise that both signals describe the \emph{answer} rather than whether the evidence supports it, so they inherit the model's fluency and stay over-confident when the passages are wrong. Since Dual is computed before generation, its score is not biased by the answer's fluency, and it is cheaper, as it lets the system deflect without generating at all.

\section{Conclusion}\label{sec:conclusion}

In this paper, we study confidence estimation for KB-VQA. We propose \textbf{Dual}, an MLP probe trained on a frozen VLM's hidden states, trained by contrastively ablating the image and the retrieved context of the question.

Across three VLMs and three datasets, Dual is significantly better calibrated than the strongest baseline, in-domain and OOD, and has the highest mean AUROC in-domain.
It has the lowest ECE from oracle context to no context, and when evidence is missing it leans toward refusing rather than hallucinating. 
It gives the best serve-or-deflect trade-off (highest PRR) under real retrieval.
It reaches all of this with a single call and a small probe, reading the confidence from the same forward pass that produces the answer. 
Reading the hidden state after the answer (Dual-Post, Dual-Post-log) helps discrimination only with oracle context and hurts calibration once retrieval is imperfect.

This makes Dual practical for production KB-VQA systems. Because it stays calibrated as retrieval degrades, a system can fix one threshold that serves answers when they are likely right and deflects when not. 
In future work, the same single-pass signal could serve as a training reward, improving the precision--accuracy trade-off of KB-VQA.

\section*{Limitations}

\paragraph{Inference cost.}
Dual only adds one small MLP on top of hidden states that the model already computes when it generates the answer. We count the cost the same way for every hidden-state probe in Table~\ref{tab:approach_comparison}. To use Dual, the serving system must give access to these hidden states. Serving tools that only return tokens and log-probabilities, such as vLLM at the time of writing, need a second forward pass to get them, and this is how we ran our experiments. This is a limit of current tools, not of the method, and it applies in the same way to BICR, SAPLMA, and P(I Know).

\paragraph{Per-model training.}
A probe is trained on the hidden states of one VLM and on that VLM's own answers, so it can hardly be reused for another model. For each model and each training dataset, we first run the VLM four times (once per view) over 15k training and 1--5k validation examples. Training the probe itself is cheap. We choose the hyperparameters on a validation set with oracle context, which may favour that setting.

\paragraph{Threshold selection.}
The serve-or-deflect curves ($\S$\ref{sec:eval_deflection}) cover every threshold, and $\Phi_1$ scores a fixed threshold of $0.5$. A deployed system still has to pick one operating point. We do not select it on held-out data, and we do not test whether a threshold chosen under one retriever keeps its precision under another. $\Phi_1$ counts a wrong answer as $-1$ and a refusal as $0$. Other costs would lead to a different threshold. Dual is the best-calibrated method, but it is not perfect. With no context it is under-confident ($\S$\ref{sec:eval_retrieval}), so a fixed threshold refuses too often there.

\paragraph{Misleading evidence and the view ablation.}
The hardest case is a passage that looks right but is wrong. We trained with hard negatives, which are passages about a similar but \emph{different} entity (Appendix~\ref{app:dual}). On average they did not help more than random passages (Table~\ref{tab:views}). We did not test a harder case, a passage about the \emph{right} entity that gives a wrong fact, for example the correct building with the wrong construction year. All our negatives change the entity, so the probe never learns to doubt a passage that names the right entity. We expect it to stay over-confident on such passages. Creating negatives that change only the fact is a natural next step. Our ablation also treats the two sources differently. We change the context in three ways, but we only black out the image, as BICR does.

\paragraph{Statistical power.}
The tables show one seed and one generation run per cell, but we also did repeated runs on the same method and model. Training a probe with a different seed changed its results by at most $0.4$ points, and repeating the generation changed them by about one point (Appendix~\ref{app:baselines_metrics}).
Since most numbers barely change between runs, we report a single run to keep the tables readable. With $1{,}200$ test questions, the confidence interval is still about $\pm3$ points for AUROC and $\pm2$ points for ECE. Dual's AUROC lead over the best baseline is significant on the E-VQA mean but not on the InfoSeek mean, and in three of the six per-model in-domain cells. 

\paragraph{Training data and retrieval setup.}
All probes are trained with oracle context on one dataset (InfoSeek, or E-VQA for the E-VQA columns) and then used on the other datasets without retraining. A probe trained on the passages a real system retrieves may give different results. We do not retrieve from the original knowledge base. Instead, each dataset has its own smaller KB of about 15.7k articles, made of the gold articles of all test questions plus 15k random articles, cut into 2000-character chunks (Table~\ref{tab:data_sizes}). Every gold article is in this KB, so our retrieval quality and our retrieval-robustness results hold for this KB only. Retrieving from the full KB is harder and gives worse passages, so the confidence methods may behave differently there.

\paragraph{Scope.}
We evaluate three open-weight VLMs from three families with 26 to 38B parameters, on English benchmarks with short answers, but have not tested the approach on small or large LLMs.

\paragraph{Task accuracy \& LLM-as-a-judge.}
We score answers with a simple fixed rule. 
An answer is correct if it contains the gold answer as whole words. This rule misses some correct answers that are worded or formatted differently, which adds a little noise to the training labels and to the evaluation. To check that this does not change our conclusions, we also scored the InfoSeek runs with Jina-v4 using an LLM judge. 
The judge is less strict and raises each model's accuracy by about $5$ points. AUROC changes by only about $2$ points on average, and the top of the ranking mostly stays the same. We therefore keep the simple rule, which is cheaper and easy to reproduce. Finally, the probes need access to hidden states, so they cannot be used with models that are only available through an API.

\bibliography{27_naacl_confidence}

\clearpage
\appendix

\section{Method Details}
\label{app:setup}

This section follows the structure of $\S$\ref{sec:dual_grounding_probe}.

\subsection{Multi-view extraction}
\label{app:dual}

\paragraph{Views and readout.}
Every view is fed through the same prompt as generation, with the same system prompt and the same user-turn layout (Appendix~\ref{app:prompts}), rendered with the model's chat template. The probe reads the hidden state at the last token of this rendered prompt, which is the end of the assistant header (\texttt{add\_generation\_prompt}). 
We disable thinking mode for every model, to keep that factor constant. The black image $\varnothing_v$ is a solid black RGB image with the same size as the original, so the number of image tokens does not change.

\paragraph{Context views.}
The modified context $\tilde{c}$ is built in one of three ways.
\begin{itemize}
    \item \textbf{Empty} ($\varnothing_c$). The \texttt{Context:} line is dropped, so the prompt is the closed-book prompt.
    \item \textbf{Random} ($c_{\mathrm{rand}}$). The context is the full oracle context of another question from the same training split. The pairing is a seeded random permutation of the questions that have a context, reshuffled until no question is paired with itself, so each question gets exactly one other question's passage and each passage is used once. If the partner's passage is identical to the question's own, the first different passage in the pool is used instead. With sharded extraction, the permutation is computed within each shard.
    \item \textbf{Hard} ($c_{\mathrm{hard}}$). The context is a topically similar passage about a different entity, mined without a model. For each gold entity, a seeded random pool of 100k knowledge-base passages is ranked by TF-IDF cosine similarity to the gold passage, and the 5 closest non-gold passages are kept. Each question is assigned one of them deterministically, so questions about the same entity get different negatives. A question without a hard negative falls back to its random negative.
\end{itemize}
Dual uses $\mathcal{C}=\{\varnothing_c,c_{\mathrm{rand}}\}$, and the other combinations are ablated in Appendix~\ref{app:ablations}.

\paragraph{Per-model layer choice.}
The four layers sit at fixed relative depths in the upper half of the stack (${\approx}0.50$, $0.625$, $0.75$, and $0.81$--$0.85$). We exclude the final layer, which is specialised for next-token prediction, because intermediate layers carry the most linearly decodable correctness
signal~\cite{2023_Azaria_InternalState,2026_Zhou_FinalLayera}. Fixing relative depth instead of layer indices makes the choice comparable across models with different depths, and the depths are not tuned per model. Table~\ref{tab:repr} confirms that they beat the final layer on all three models.

\begin{table}[t]
\centering
\small
\setlength{\tabcolsep}{4pt}
\begin{tabular}{@{}l c c l r@{}}
\toprule
\textbf{Model} & \textbf{$L$} & \textbf{$d$} & \textbf{Probe layers} & \textbf{$4d$} \\
\midrule
Qwen3.6 35B    & 40 & 2048 & $[20,25,30,34]$ &  8{,}192 \\
Gemma 4 26B & 30 & 2816 & $[15,19,22,25]$ & 11{,}264 \\
InternVL3.5 38B    & 64 & 5120 & $[32,40,48,52]$ & 20{,}480 \\
\bottomrule
\end{tabular}
\caption{\textbf{Per-model probe layer choice.} $L$ = decoder layers, $d$ = hidden size, $4d$ = probe input dimension.}
\label{tab:probe_layers}
\end{table}

\subsection{Probe training}
\label{app:training}

\paragraph{Training setup.}
Hidden states are extracted from the frozen VLM in fp16, and correctness labels come from the VLM's own answers on the training split ($\S$\ref{sec:evaluation}). Every trained method is fit separately for each model and each training split.

\paragraph{Probe architecture and size.}
Following BICR~\cite{2026_Khanmohammadi_GroundedGuessing}, $g_\phi$ is a stack of $\mathrm{Linear}\!\to\!\mathrm{ReLU}\!\to\!\mathrm{Dropout}$ blocks followed by a final Linear layer that outputs a single logit. We write a hidden stack by its widths, where each number is one hidden layer, so \texttt{256-128} has two hidden layers ($4d\to256\to128\to1$, three Linear layers in total), \texttt{1024-512-256} has three, and \texttt{linear} has none ($4d\to1$). The probe's size is dominated by the $4d\times w_1$ input projection ($w_1$ = first hidden width), so it grows with $d$.

The mixture-of-experts Qwen3.6 35B and Gemma 4 26B (3B and 4B active parameters) have small hidden sizes, while the dense InternVL3.5 38B has the largest (Table~\ref{tab:probe_layers}). The selected Dual probes range from a linear head ($8.2$k parameters, Qwen3.6 35B) to \texttt{1024-512} ($21.5$M, InternVL3.5 38B, Table~\ref{tab:probe_hparams}). The final-layer BICR probes are smaller ($1.3$--$2.8$M, input $d$ instead of $4d$). A linear head reaches the MLP's AUROC on Qwen3.6 35B and Gemma 4 26B (Table~\ref{tab:repr}), so probe size does not drive discrimination.

\paragraph{Probe loss terms.}
The full-view terms of Eq.~\eqref{eq:probe_total_loss}, with $p_i \equiv p_{\mathrm{full},i}$ and $n_{+}$, $n_{-}$ the numbers of correct and incorrect training answers, are
\begin{equation}
\begin{aligned}
\mathcal{L}_{\mathrm{BCE}} = -\frac{1}{N}\sum_{i}\bigl[\, & w_{+}\, y_i\log p_i \\ & + (1{-}y_i)\log(1{-}p_i)\bigr],
\end{aligned}
\label{eq:probe_bce}
\end{equation}
with $w_{+}=n_{-}/n_{+}$, and
\begin{equation}
\mathcal{L}_{\mathrm{Brier}} = \frac{1}{N}\sum_{i=1}^{N}\bigl(p_i - y_i\bigr)^{2}.
\label{eq:probe_brier}
\end{equation}

\paragraph{Ranking terms.}
The black image and each modified context $\tilde{c}\in\mathcal{C}$ add their own ranking term (Eq.~\eqref{eq:probe_rank}), and the terms are summed. With $p_{k,i}$ the probe's confidence on view $k$ of sample $i$, the ranking term of view $k$ is
\begin{equation}
\mathcal{L}^{k}_{\mathrm{rank}} = \frac{\sum_{i} y_i\, \mathrm{ReLU}\bigl(\gamma_k - (p_{\mathrm{full},i} - p_{k,i})\bigr)}{\sum_{i} y_i}
\label{eq:rank_terms}
\end{equation}
for $k\in\{\varnothing_v,\varnothing_c,c_{\mathrm{rand}},c_{\mathrm{hard}}\}$ (black image, empty context, random context, and hard-negative context).
For Dual ($\mathcal{C}=\{\varnothing_c,c_{\mathrm{rand}}\}$), the retrieval part of Eq.~\eqref{eq:probe_total_loss} is
\begin{equation}
\lambda_{\varnothing_c}\,\mathcal{L}^{\varnothing_c}_{\mathrm{rank}} + \lambda_{c_{\mathrm{rand}}}\,\mathcal{L}^{c_{\mathrm{rand}}}_{\mathrm{rank}}.
\end{equation}
Each term has its own weight $\lambda_k$ and margin $\gamma_k$. 
When a variant uses both random and hard negatives, those two terms share one weight and one margin ($\lambda_{c_{\mathrm{rand}}}=\lambda_{c_{\mathrm{hard}}}$, $\gamma_{c_{\mathrm{rand}}}=\gamma_{c_{\mathrm{hard}}}$).

\paragraph{Hyperparameter search and optimisation.}
We select hyperparameters with a 20--50-trial Optuna search, using the TPE sampler seeded with the run seed. Each trial is ranked by $0.6\,\mathrm{AUROC}+0.4\,(1-\mathrm{ECE})$ on the validation split, with ECE over 10 equal-width bins. The search space is as follows.
\begin{itemize}
    \item hidden stack $\in$ \{\texttt{linear}, \texttt{256}, \texttt{512}, \texttt{256-128}, \texttt{512-256}, \texttt{1024-512}, \texttt{1024-512-256}\},
    \item dropout $\in\{0,0.1,0.3,0.5\}$ (also $0.6$ for InternVL3.5 38B),
    \item learning rate $\in[10^{-5},10^{-3}]$ and weight decay $\in[10^{-6},10^{-3}]$ (both log-uniform),
    \item Brier weight $\beta\in[0,0.5]$, ranking weights $\lambda_{\varnothing_v},\lambda_{\varnothing_c},\lambda_{c_{\mathrm{rand}}}\in[0.01,0.3]$, and margins $\gamma_{\varnothing_v},\gamma_{\varnothing_c},\gamma_{c_{\mathrm{rand}}}\in[0.05,0.25]$.
\end{itemize}
The parameter budget on the hidden stack excludes the input projection, so the same options are searchable for every model. Each probe is trained with Adam (weight decay as an L2 penalty), batch size 32, and gradient-norm clipping at 1.0, for up to 200 epochs. Training stops early after 20 epochs without improvement in the validation score, and the saved probe is the epoch with the best validation score. Input features are not normalised.

\begin{table}[t]
\centering
\small
\setlength{\tabcolsep}{4pt}
\begin{tabular}{@{}l ccc@{}}
\toprule
& \textbf{Qwen3.6} & \textbf{Gemma 4} & \textbf{InternVL3.5} \\
& \textbf{35B} & \textbf{26B} & \textbf{38B} \\
\midrule
Hidden stack & \texttt{linear} & \texttt{256-128} & \texttt{1024-512} \\
Parameters & 8.2k & 2.92M & 21.5M \\
Dropout & 0.1 & 0.5 & 0.6 \\
Learning rate & $1.3{\times}10^{-4}$ & $7.9{\times}10^{-5}$ & $1.0{\times}10^{-5}$ \\
Weight decay & $5.4{\times}10^{-5}$ & $6.8{\times}10^{-6}$ & $1.4{\times}10^{-5}$ \\
Brier weight $\beta$ & 0.02 & 0.48 & 0.21 \\
\midrule
$\lambda_{\varnothing_v}$ / $\gamma_{\varnothing_v}$ & 0.02 / 0.16 & 0.14 / 0.06 & 0.12 / 0.14 \\
$\lambda_{\varnothing_c}$ / $\gamma_{\varnothing_c}$ & 0.29 / 0.14 & 0.05 / 0.10 & 0.22 / 0.16 \\
$\lambda_{c_{\mathrm{rand}}}$ / $\gamma_{c_{\mathrm{rand}}}$ & 0.01 / 0.06 & 0.09 / 0.11 & 0.20 / 0.09 \\
\bottomrule
\end{tabular}
\caption{\textbf{Selected Dual probe per model} (InfoSeek-trained, seed 42, the checkpoint used in all InfoSeek-trained results). Ranking weights $\lambda$ and margins $\gamma$ for the black-image ($\varnothing_v$), empty-context ($\varnothing_c$) and random-context ($c_{\mathrm{rand}}$) views.}
\label{tab:probe_hparams}
\end{table}

\clearpage
\section{Evaluation Setup}
\label{app:evaldetails}

This section adds the details behind the setup in $\S$\ref{sec:evaluation}.

\subsection{Datasets}
\label{app:evaldata}

Each evaluation set is sampled once from the dataset's evaluation split and then frozen, using only questions whose image is available.
The InfoSeek set is disjoint from the $15$k/$5$k training and validation split of the probes. We checked that no training question appears in it. The ViQuAE set is $1{,}200$ sampled questions minus $28$ questions whose gold article is missing from the knowledge base.
Every InfoSeek number in the paper uses the same $1{,}200$ questions and images, and only the context differs between settings.

\subsection{Retrieval}
\label{app:retrieval_setup}

\paragraph{Our KB.}
The $15$k random articles are drawn uniformly from the original KB with seed $42$ (sizes in Table~\ref{tab:data_sizes}). 
Embedding a multi-million-article KB with a multimodal retriever is infeasible, so both retrievers search this smaller KB.
Every gold article is in our KB, so retrieval quality is limited only by the retriever. Retrieval over the original KB would add more distractors (see Limitations).

\paragraph{Retrievers.}
\textbf{Jina-v4}~\cite{2025_Gunther_JinaEmbeddingsV4Universal} is a universal multimodal embedder. We query it with the image and the question, its native image$+$text$\to$text direction, and it scores each chunk by dense cosine similarity. \textbf{ColPali}~\cite{2025_Faysse_ColPaliEfficient} (\texttt{colpali-v1.3}) is a late-interaction retriever that scores each chunk by MaxSim over the query's patch embeddings. We query it with the image only, which is its best mode.

\begin{table*}[t]
\centering
\small
\setlength{\tabcolsep}{4pt}
\begin{tabular}{@{}l l cc cc c ccc@{}}
\toprule
& & \multicolumn{4}{c}{\textbf{Questions}} & \multicolumn{4}{c}{\textbf{KB (articles)}} \\
\cmidrule(lr){3-6}\cmidrule(lr){7-10}
& & \multicolumn{2}{c}{Original} & \multicolumn{2}{c}{Ours} & Original & \multicolumn{3}{c}{Ours} \\
\cmidrule(lr){3-4}\cmidrule(lr){5-6}\cmidrule(lr){7-7}\cmidrule(lr){8-10}
\textbf{Dataset} & \textbf{Role} & Train & Val / Test & Train/Val & Eval & & Articles & Gold & Chunks \\
\midrule
InfoSeek & in-domain & 934k & 73.6k / -- & 15k/5k & 1{,}200 & 6.08M & 15{,}651 & 654 & 27{,}733 \\
E-VQA & in-domain, OOD & 212k & -- / 5.8k & 15k/1k & 1{,}200 & 2.00M & 15{,}644 & 652 & 54{,}781 \\
ViQuAE & OOD & 1.2k & -- / 1.3k & -- & 1{,}172 & 1.50M & 15{,}895 & 900 & 43{,}463 \\
\bottomrule
\end{tabular}
\caption{\textbf{Dataset sizes} (extends Table~\ref{tab:data}). Our KB holds the gold articles of all evaluation questions plus 15k random articles, in 2000-character chunks. Questions can share an entity, so there are fewer gold articles than questions.}
\label{tab:data_sizes}
\end{table*}

\subsection{Baselines and Metrics}
\label{app:baselines_metrics}

\paragraph{Probe-free baselines.}
All prompts are in Appendix~\ref{app:prompts}.
\begin{itemize}[nosep, leftmargin=*]
\item \textbf{Sequence-Likelihood (Seq-Lik.)} is the length-normalised answer likelihood over the $L$ generated tokens, with $p_t$ the probability of the $t$-th answer token,
\begin{equation}
\ell=\exp\Bigl(\frac{1}{L}\sum_{t=1}^{L} \log p_t\Bigr),
\label{eq:seqlik}
\end{equation}
used directly as an uncalibrated ($T{=}1$) confidence.
\item \textbf{Temp-Scaling} rescales Seq-Lik.\ with one temperature $T$,
\begin{equation}
s=\ell^{1/T}=\exp\Bigl(\frac{1}{TL}\sum_{t=1}^{L}\log p_t\Bigr),
\label{eq:tempscaling}
\end{equation}
so $T<1$ lowers the confidence of every answer. $T$ is fitted per model by minimising negative log-likelihood on the 5k InfoSeek validation split with oracle context (Qwen3.6 35B $T{=}0.28$, Gemma 4 26B $0.05$, InternVL3.5 38B $0.30$) and applied unchanged to every evaluation set. It is read from the same generation run as Seq-Lik. Because the map is strictly monotone, its AUROC equals Seq-Lik.'s and only its calibration differs, so the two share one row (Seq-L./T.-Scale) in Table~\ref{tab:sweep_auroc}.
\item \textbf{P(True)} uses a second call, with the image, the question, and the generated answer (without the retrieved context or the system prompt), that asks whether the answer is correct. The confidence is the softmax probability of ``B'' (yes) over ``A'' (no).
\item \textbf{Self-Probing} uses a second call with the same inputs that asks for a confidence from 0 to 100. The number is parsed and divided by 100.
\end{itemize}

\paragraph{Trained baselines.}
All trained baselines are fit on the same training splits and correctness labels as our probes.
\begin{itemize}[nosep, leftmargin=*]
\item \textbf{LARS}~\cite{2025_Yaldiz_NotDesign} teacher-forces the generated answer through the VLM to get each answer token's probability, writes the probabilities as discrete probability tokens interleaved with the question and answer, and fine-tunes a RoBERTa-base scorer (125M parameters) to predict correctness. It is trained with the fixed recipe of the LeMUQ paper (3 epochs, learning rate $5{\times}10^{-6}$) without a search. At inference it costs one teacher-forcing pass plus the scorer.
\item \textbf{LeMUQ}~\cite{2026_Binz_UncertaintyQuantification} works like LARS, but with four probabilities per answer token, obtained by teacher-forcing under the full input and with the context, the image, and both removed. Its scorer is initialised from the trained LARS scorer and trained with the same fixed recipe. At inference it costs four teacher-forcing passes plus the scorer (Table~\ref{tab:approach_comparison}).
\item \textbf{BICR}~\cite{2026_Khanmohammadi_GroundedGuessing} is an MLP probe on the final-layer hidden state at the last prompt token, trained with the class-weighted BCE, the Brier term, and the black-image ranking term, i.e.\ Eq.~\eqref{eq:probe_total_loss} with no context views ($\mathcal{C}=\emptyset$). It differs from Dual in two ways. It has no context views, and it reads the final layer instead of four mid-stack layers. It uses the same head search and Optuna protocol as Dual (Appendix~\ref{app:training}), so the comparison isolates the training objective and the layer choice.
\end{itemize}

\paragraph{Metric computation.}
The metrics of $\S$\ref{sec:evaluation} are computed as follows (PRR is defined there, Eq.~\eqref{eq:prr}), over the $n$ questions of an evaluation set.
\begin{itemize}[nosep, leftmargin=*]
\item \textbf{Task accuracy} is the fraction of correct answers,
\begin{equation}
\mathrm{Acc} = \frac{1}{n}\sum_{i=1}^{n} Y_i,
\label{eq:acc}
\end{equation}
where $Y_i{=}1$ if a gold alias of question $i$ appears in the answer as whole words (soft match). Before matching, answers and aliases are lower-cased and stripped of punctuation and articles. A numeric gold answer also matches if a number in the answer lies in the gold range. All methods of one model use the same labels $Y_i$.
\item \textbf{MRR@5} averages the reciprocal rank of the gold article,
\begin{equation}
\mathrm{MRR@5} = \frac{1}{n}\sum_{i=1}^{n} \frac{1}{\mathrm{rank}_i},
\label{eq:mrr}
\end{equation}
where $\mathrm{rank}_i$ is the position of the first chunk from the gold article among the top-5 retrieved chunks, and $1/\mathrm{rank}_i{=}0$ if none is in the top 5. Some E-VQA questions are two-hop and have two gold articles. For these, $1/\mathrm{rank}_i$ is replaced by the average precision over both articles, which also credits finding the second one.
\item \textbf{AUROC}, with $s_i$ the confidence of sample $i$, is
\begin{equation}
\mathrm{AUROC} = \Pr\bigl(s_i > s_j \mid Y_i{=}1,\, Y_j{=}0\bigr).
\label{eq:auroc}
\end{equation}
\item \textbf{ECE}, computed over $M{=}10$ equal-width bins $B_1,\dots,B_M$ on $[0,1]$, with $\mathrm{acc}(B_m)$ the fraction of correct answers and $\mathrm{conf}(B_m)$ the mean confidence in bin $m$, is
\begin{equation}
\mathrm{ECE} = \sum_{m=1}^{M} \frac{|B_m|}{n}\,\bigl|\mathrm{acc}(B_m) - \mathrm{conf}(B_m)\bigr|.
\label{eq:ece}
\end{equation}
\end{itemize}
Every score is used directly as the confidence, with no recalibration beyond Temp-Scaling's fitted $T$. Every cross-model aggregate in the tables (the Overall-Mean columns and Tables~\ref{tab:sweep_auroc} and~\ref{tab:ours}) is the unweighted mean of the per-model values. The reliability figures (Figures~\ref{fig:sweep}, \ref{fig:sweep_appendix}, and~\ref{fig:evqa_robustness}) instead pool the three models' samples, for both the reliability curves and the ECE values in their keys.

\paragraph{Significance tests.}
Each $^{*}$ compares Dual with the best baseline of that cell on the same samples. The ECE bootstrap uses $3{,}000$ resamples. An Overall-Mean cell combines the three per-model statistics with equal weight. An OOD cell combines ViQuAE and E-VQA by size. Besides the eight in-domain cells of each metric, the four OOD cells of each metric and the three panels of Fig.~\ref{fig:sweep} are each a separate Bonferroni family.

\paragraph{Measurement noise.}
Re-running the full generation and scoring pass is not bit-exact despite greedy decoding (batched vLLM decoding), and this test-retest noise is ${\approx}\pm1$ point for AUROC and probe ECE. Re-fitting a probe with another seed moves results by ${\leq}0.4$ points.

\subsection{Licenses and Intended Use}
\label{app:licenses}

Table~\ref{tab:licenses} lists the license of every dataset and model we use. We use all of them for non-commercial research only, which their terms allow. The images come from the source collections listed, and each image keeps the license of its source.

\begin{table}[t]
\centering
\scriptsize
\setlength{\tabcolsep}{3pt}
\begin{tabular}{@{}p{1.55cm} p{2.25cm} p{3.4cm}@{}}
\toprule
\textbf{Artifact} & \textbf{Component} & \textbf{License} \\
\midrule
InfoSeek & Questions, answers & Apache 2.0 \\
\cite{2023_Chen_CanPretrained} & Images (OVEN) & terms of each source collection \\
 & KB (Wikipedia) & CC BY-SA \\
\midrule
E-VQA & Questions, answers, KB & Apache 2.0 (release repo); Wikipedia text CC BY-SA \\
\cite{2023_Mensink_EncyclopedicVQA} & Images (iNaturalist 2021) & iNaturalist terms, non-commercial research \\
 & Images (Landmarks v2) & CC BY without NoDerivs, per image \\
\midrule
ViQuAE & Questions, answers & CC BY 4.0 (code: MIT) \\
\cite{2022_Lerner_ViQuAEDataset} & Images (Commons) & license of each image \\
 & KB (Wikipedia) & CC BY-SA \\
\midrule
Qwen3.6-35B-A3B & VLM & Apache 2.0 \\
gemma-4-26B-A4B-it & VLM & Apache 2.0 \\
InternVL3.5-38B & VLM & Apache 2.0 \\
jina-embeddings-v4 & Retriever & Qwen Research License \\
colpali-v1.3 & Retriever & MIT (adapter); base PaliGemma under the Gemma Terms of Use \\
RoBERTa-base & LARS/LeMUQ scorer & MIT \\
\bottomrule
\end{tabular}
\caption{\textbf{Licenses} of the datasets and models we use, as stated by their release pages.}
\label{tab:licenses}
\end{table}

\twocolumn[{\centering
\begin{minipage}{\textwidth}
\captionsetup{hypcap=false}%
\centering
\resizebox{\textwidth}{!}{%
\begin{tabular}{@{}l cccc cccc cc@{}}
\toprule
& \multicolumn{4}{c}{\textbf{InfoSeek}} & \multicolumn{4}{c}{\textbf{E-VQA}} & \multicolumn{2}{c}{\textbf{OOD (zero-shot)}} \\
\cmidrule(lr){2-5}\cmidrule(lr){6-9}\cmidrule(lr){10-11}
\textbf{Method} & \textbf{Oracle} & \makecell{\textbf{Multimodal}\\\textbf{Jina}} & \makecell{\textbf{Multimodal}\\\textbf{ColPali}} & \makecell{\textbf{No}\\\textbf{context}} & \textbf{Oracle} & \makecell{\textbf{Multimodal}\\\textbf{Jina}} & \makecell{\textbf{Multimodal}\\\textbf{ColPali}} & \makecell{\textbf{No}\\\textbf{context}} & \textbf{ViQuAE} & \textbf{E-VQA} \\
\midrule
& \multicolumn{10}{c}{\scriptsize\itshape Model / Retrieval Performance} \\
\midrule
\textit{Task acc.\ (\%)} & \textit{60.4} & \textit{35.9} & \textit{27.0} & \textit{24.2} & \textit{43.9} & \textit{34.1} & \textit{14.4} & \textit{14.6} & \textit{65.2} & \textit{34.1} \\
\textit{MRR@5} & \textit{--} & \textit{48.2} & \textit{22.9} & \textit{--} & \textit{--} & \textit{35.7} & \textit{7.5} & \textit{--} & \textit{61.8} & \textit{35.7} \\
\midrule
& \multicolumn{10}{c}{\scriptsize\itshape AUROC$\uparrow$ / ECE$\downarrow$} \\
\midrule
Seq-Lik. & 75.3 / 24.7 & 75.1 / 48.9 & 69.9 / 51.8 & 73.5 / 37.9 & 78.6 / 33.6 & 73.8 / 47.2 & 66.1 / 58.1 & 74.1 / 46.4 & \textbf{81.6} / 25.6 & 73.8 / 47.2 \\
Temp-Scaling & 75.3 / 8.1 & 75.1 / 26.8 & 69.9 / 26.5 & 73.5 / \textbf{5.4} & 78.6 / 7.7 & 73.8 / 21.2 & 66.1 / 26.0 & 74.1 / 10.0 & \textbf{81.6} / 10.5 & 73.8 / 21.2 \\
P(True) & 50.9 / 32.3 & 59.0 / 33.3 & 62.7 / 39.8 & 59.1 / 49.5 & 54.5 / 31.0 & 55.4 / 33.1 & 62.6 / 48.2 & 58.7 / 55.1 & 62.2 / 24.0 & 55.4 / 33.1 \\
Self-Probing & 54.4 / 29.0 & 65.9 / 42.5 & 63.5 / 50.5 & 60.6 / 59.0 & 55.4 / 34.4 & 58.1 / 39.5 & 52.0 / 64.1 & 58.7 / 63.5 & 69.4 / 21.6 & 58.1 / 39.5 \\
\midrule
LARS & 79.7 / 11.3 & 72.8 / 28.1 & 70.3 / 32.3 & 72.1 / 32.0 & 83.4 / 11.2 & 69.7 / 18.8 & 80.2 / 25.1 & \textbf{76.7} / 27.3 & 57.2 / 20.8 & 52.2 / 29.5 \\
LeMUQ & 79.2 / 15.9 & 72.0 / 30.0 & 71.9 / 34.4 & 72.4 / 32.5 & 81.9 / 18.1 & 70.6 / 26.1 & 77.7 / 30.0 & 74.1 / 35.5 & 58.2 / 25.5 & 49.0 / 36.5 \\
BICR & 78.6 / \textbf{2.1} & 76.4 / 9.8 & 67.5 / 12.9 & 57.6 / 26.5 & 87.5 / 9.1 & 81.4 / 11.4 & 71.0 / 17.2 & 63.1 / 17.9 & 77.2 / 10.0 & 73.4 / 9.5 \\
\midrule
\textbf{Dual (ours)} & 81.3 / 2.4 & \textbf{80.2} / \textbf{3.6} & \textbf{73.8} / \textbf{5.3} & \textbf{76.9} / 14.9 & 88.5 / \textbf{7.1} & 84.8 / 6.1 & 78.4 / 9.1 & 73.4 / 11.0 & 75.1 / \textbf{4.4} & \textbf{75.1} / \textbf{5.7} \\
\textbf{Dual-Post (ours)} & 82.7 / 2.8 & 79.2 / 13.9 & 72.9 / 14.7 & 69.6 / 20.2 & 88.6 / 8.6 & 85.1 / \textbf{4.6} & 80.5 / \textbf{4.5} & 72.0 / 6.7 & 78.6 / 5.0 & 66.7 / 9.3 \\
\textbf{Dual-Post-log (ours)} & \textbf{83.7} / 7.5 & 75.0 / 26.3 & 72.8 / 28.9 & 70.8 / 16.2 & \textbf{89.1} / 11.6 & \textbf{85.2} / 11.5 & \textbf{82.9} / 7.8 & 70.6 / \textbf{4.1} & 76.1 / 15.0 & 68.7 / 21.5 \\
 
\bottomrule
\end{tabular}
}
\captionof{table}{\textbf{Full results, Qwen3.6 35B} (AUROC$\uparrow$/ECE$\downarrow$, bold marks the best per column). \textit{Italic}: task accuracy and MRR@5 of the retriever in each column. E-VQA columns use E-VQA-trained probes, and OOD columns use InfoSeek-trained probes, zero-shot. Seq-Lik.\ and Temp-Scaling ($T{=}0.28$) come from the same run and share AUROC.}
\label{tab:full_q36}
\end{minipage}
\vspace{1.5\baselineskip}}]
\section{Full Results}
\label{app:full_results}

Tables~\ref{tab:full_q36} (Qwen3.6 35B), \ref{tab:full_gemma} (Gemma 4 26B), and~\ref{tab:full_internvl} (InternVL3.5 38B) give the per-model AUROC/ECE behind the three-model averages of Tables~\ref{tab:main_q36}, \ref{tab:main_q36_ood}, \ref{tab:sweep_auroc}, and~\ref{tab:ours}. E-VQA has the same four retrieval settings as InfoSeek, with the E-VQA-trained probes. They also show separately what the main tables only show averaged, namely ColPali apart from Jina-v4, and ViQuAE and zero-shot E-VQA instead of their size-weighted OOD average. Rows follow the main-text tables, with the probe-free methods first, then the trained baselines, then our three probes.

The per-model tables show the same picture as the main-text averages. Across the 30 cells (three models and ten settings), Dual has a lower ECE than all seven baselines in 20 cells and a lower ECE than BICR, the strongest baseline, in 24. The probe-free methods are poorly calibrated in-domain, with Seq-Lik.\ reaching $25$ to $81$ ECE, and the log-prob probes LARS and LeMUQ lie in between at $4$ to $36$. The hidden-state probes BICR and Dual stay close to the diagonal with oracle context and separate as the context gets worse. With no context, Dual's ECE is $3.0$ to $16.8$, compared with $7.9$ to $26.5$ for BICR and $10.6$ to $35.5$ for LARS and LeMUQ.

For discrimination, the trained probes rank far better than the verbalised methods, whose in-domain AUROC for P(True) and Self-Probing ranges from $36$ to $70$, often near or below chance. Among the trained probes the gaps are small.

The models differ mainly in how hard the task is for the probes. Gemma 4 26B gives the highest AUROC for every trained probe, $83$ to $94$ in-domain, so the probes are closest together there. On E-VQA, Dual is the best-calibrated method on this model with oracle context ($3.7$ ECE), and Dual-Post-log is best under Jina-v4 and ColPali ($5.5$ and $6.0$). Under Jina-v4, BICR is the best-calibrated baseline ($6.4$ compared with $7.6$ for Dual).
Qwen3.6 35B and InternVL3.5 38B give lower AUROC, with trained-probe means of $75.8$ and $76.9$ in-domain, and InternVL3.5 38B is the only model where BICR ranks better than Dual on InfoSeek with oracle context and with Jina-v4.

With oracle context, Dual-Post or Dual-Post-log has the best AUROC on Qwen3.6 35B and InternVL3.5 38B, while Dual is best on Gemma 4 26B on both datasets. With retrieved or no context, the post-answer variants are clearly worse calibrated than Dual on Qwen3.6 35B (mean ECE $10.8$ and $15.8$ compared with $8.3$), about as well calibrated on Gemma 4 26B, and better calibrated on InternVL3.5 38B ($8.5$ and $8.3$ compared with $11.5$), which gives the average gap in Table~\ref{tab:ours} ($\S$\ref{sec:prism_results}).

\begin{table*}[t]
\centering
\resizebox{\textwidth}{!}{%
\begin{tabular}{@{}l cccc cccc cc@{}}
\toprule
& \multicolumn{4}{c}{\textbf{InfoSeek}} & \multicolumn{4}{c}{\textbf{E-VQA}} & \multicolumn{2}{c}{\textbf{OOD (zero-shot)}} \\
\cmidrule(lr){2-5}\cmidrule(lr){6-9}\cmidrule(lr){10-11}
\textbf{Method} & \textbf{Oracle} & \makecell{\textbf{Multimodal}\\\textbf{Jina}} & \makecell{\textbf{Multimodal}\\\textbf{ColPali}} & \makecell{\textbf{No}\\\textbf{context}} & \textbf{Oracle} & \makecell{\textbf{Multimodal}\\\textbf{Jina}} & \makecell{\textbf{Multimodal}\\\textbf{ColPali}} & \makecell{\textbf{No}\\\textbf{context}} & \textbf{ViQuAE} & \textbf{E-VQA} \\
\midrule
& \multicolumn{10}{c}{\scriptsize\itshape Model / Retrieval Performance} \\
\midrule
\textit{Task acc.\ (\%)} & \textit{49.9} & \textit{31.0} & \textit{16.3} & \textit{14.2} & \textit{42.6} & \textit{33.2} & \textit{8.7} & \textit{8.4} & \textit{58.7} & \textit{33.2} \\
\textit{MRR@5} & \textit{--} & \textit{48.2} & \textit{22.9} & \textit{--} & \textit{--} & \textit{35.7} & \textit{7.5} & \textit{--} & \textit{61.8} & \textit{35.7} \\
\midrule
& \multicolumn{10}{c}{\scriptsize\itshape AUROC$\uparrow$ / ECE$\downarrow$} \\
\midrule
Seq-Lik. & 76.0 / 45.4 & 76.9 / 60.8 & 80.9 / 74.0 & 82.8 / 76.4 & 81.5 / 51.3 & 77.4 / 58.8 & 74.5 / 80.9 & 68.6 / 79.2 & 81.3 / 37.1 & 77.4 / 58.8 \\
Temp-Scaling & 76.0 / 19.3 & 76.9 / 18.3 & 80.9 / 15.8 & 82.8 / 17.6 & 81.5 / 11.2 & 77.4 / 12.7 & 74.5 / 14.4 & 68.6 / 11.2 & 81.3 / 17.2 & 77.4 / 12.7 \\
P(True) & 48.6 / 40.6 & 47.0 / 33.5 & 52.6 / 21.0 & 55.9 / 17.7 & 46.4 / 33.6 & 47.1 / 32.2 & 43.1 / 17.7 & 41.3 / 21.6 & 51.6 / 54.7 & 47.1 / 32.2 \\
Self-Probing & 42.5 / 43.6 & 47.8 / 57.7 & 44.1 / 75.6 & 46.5 / 83.9 & 35.8 / 51.8 & 41.0 / 54.1 & 41.1 / 84.8 & 45.2 / 87.4 & 56.7 / 31.3 & 41.0 / 54.1 \\
\midrule
LARS & 86.5 / 7.6 & 86.0 / 15.2 & \textbf{91.1} / 12.8 & \textbf{91.2} / 13.5 & 92.3 / 3.9 & 88.5 / 7.8 & 90.5 / 8.7 & 86.4 / 10.6 & 75.9 / 9.7 & 72.7 / 18.2 \\
LeMUQ & 87.3 / 8.8 & 85.4 / 16.0 & 91.0 / 13.3 & 90.1 / 14.0 & 93.0 / 5.1 & 88.6 / 9.6 & \textbf{91.6} / 9.9 & \textbf{87.9} / 13.6 & 76.9 / 10.2 & 69.9 / 20.7 \\
BICR & 86.2 / 8.3 & 85.7 / 7.0 & 89.0 / 7.5 & 83.2 / 7.9 & 93.0 / 4.7 & 91.0 / 6.4 & 91.1 / 7.4 & 83.4 / 8.6 & 81.1 / 10.1 & 77.1 / 12.9 \\
\midrule
\textbf{Dual (ours)} & \textbf{89.9} / \textbf{2.8} & \textbf{87.1} / 7.5 & 90.0 / 6.0 & 87.1 / \textbf{3.6} & \textbf{94.2} / \textbf{3.7} & \textbf{91.2} / 7.6 & 89.7 / 7.2 & 84.7 / \textbf{3.0} & 83.7 / \textbf{8.5} & 75.8 / 13.3 \\
\textbf{Dual-Post (ours)} & 86.5 / 5.7 & 85.1 / 6.3 & 87.5 / 5.3 & 82.5 / 9.5 & 92.8 / 5.9 & 90.0 / 6.7 & 84.7 / 7.7 & 70.2 / 7.7 & 86.0 / 19.0 & 77.0 / 14.6 \\
\textbf{Dual-Post-log (ours)} & 88.3 / 3.3 & 86.0 / \textbf{5.6} & 87.9 / \textbf{4.1} & 84.1 / 9.2 & 93.0 / 5.2 & 88.0 / \textbf{5.5} & 83.5 / \textbf{6.0} & 69.5 / 5.2 & \textbf{86.3} / 19.1 & \textbf{79.1} / \textbf{12.6} \\
 
\bottomrule
\end{tabular}
}
\caption{\textbf{Full results, Gemma 4 26B} (AUROC$\uparrow$/ECE$\downarrow$, bold marks the best per column). \textit{Italic}: task accuracy and MRR@5 of the retriever in each column. Columns and rows are as in Table~\ref{tab:full_q36}, with InfoSeek and E-VQA each at oracle context, multimodal retrieval (Jina-v4, ColPali), and no context, then the zero-shot OOD sets ViQuAE and E-VQA under Jina-v4. The E-VQA columns use E-VQA-trained probes, and the OOD columns use InfoSeek-trained probes. Seq-Lik.\ and Temp-Scaling ($T{=}0.05$) come from the same run and share AUROC.}
\label{tab:full_gemma}
\end{table*}

\begin{table*}[t]
\centering
\resizebox{\textwidth}{!}{%
\begin{tabular}{@{}l cccc cccc cc@{}}
\toprule
& \multicolumn{4}{c}{\textbf{InfoSeek}} & \multicolumn{4}{c}{\textbf{E-VQA}} & \multicolumn{2}{c}{\textbf{OOD (zero-shot)}} \\
\cmidrule(lr){2-5}\cmidrule(lr){6-9}\cmidrule(lr){10-11}
\textbf{Method} & \textbf{Oracle} & \makecell{\textbf{Multimodal}\\\textbf{Jina}} & \makecell{\textbf{Multimodal}\\\textbf{ColPali}} & \makecell{\textbf{No}\\\textbf{context}} & \textbf{Oracle} & \makecell{\textbf{Multimodal}\\\textbf{Jina}} & \makecell{\textbf{Multimodal}\\\textbf{ColPali}} & \makecell{\textbf{No}\\\textbf{context}} & \textbf{ViQuAE} & \textbf{E-VQA} \\
\midrule
& \multicolumn{10}{c}{\scriptsize\itshape Model / Retrieval Performance} \\
\midrule
\textit{Task acc.\ (\%)} & \textit{55.6} & \textit{30.9} & \textit{20.1} & \textit{17.6} & \textit{44.1} & \textit{32.6} & \textit{12.1} & \textit{12.6} & \textit{62.1} & \textit{32.6} \\
\textit{MRR@5} & \textit{--} & \textit{48.2} & \textit{22.9} & \textit{--} & \textit{--} & \textit{35.7} & \textit{7.5} & \textit{--} & \textit{61.8} & \textit{35.7} \\
\midrule
& \multicolumn{10}{c}{\scriptsize\itshape AUROC$\uparrow$ / ECE$\downarrow$} \\
\midrule
Seq-Lik. & 70.2 / 26.8 & 65.3 / 51.1 & 65.3 / 54.5 & 70.1 / 55.0 & 74.3 / 33.7 & 65.5 / 44.6 & 66.9 / 56.1 & 71.4 / 56.6 & 72.1 / 23.5 & 65.5 / 44.6 \\
Temp-Scaling & 70.2 / 9.7 & 65.3 / 26.2 & 65.3 / 25.9 & 70.1 / 23.6 & 74.3 / 6.8 & 65.5 / 18.0 & 66.9 / 24.0 & 71.4 / 22.7 & 72.1 / \textbf{7.0} & 65.5 / 18.0 \\
P(True) & 52.6 / 31.8 & 68.4 / 32.0 & 65.9 / 43.2 & 64.9 / 59.7 & 55.1 / 34.4 & 62.9 / 32.4 & 69.5 / 48.8 & 65.2 / 63.7 & \textbf{82.1} / 18.6 & 62.9 / 32.4 \\
Self-Probing & 53.1 / 27.6 & 65.1 / 36.2 & 63.6 / 46.1 & 60.2 / 61.2 & 52.0 / 29.4 & 60.5 / 31.2 & 66.9 / 47.3 & 60.4 / 59.4 & 77.9 / 18.8 & 60.5 / 31.2 \\
\midrule
LARS & 80.7 / 9.6 & 71.5 / 29.7 & 70.6 / 32.7 & 69.9 / 30.4 & 86.6 / 11.6 & 77.3 / 22.7 & 77.1 / 30.9 & 79.9 / 25.5 & 60.7 / 18.6 & 52.1 / 28.0 \\
LeMUQ & 79.4 / 14.6 & 71.2 / 33.0 & 71.0 / 36.2 & \textbf{70.2} / 32.1 & 86.4 / 12.3 & 79.3 / 22.1 & 77.7 / 30.3 & 78.3 / 29.8 & 63.7 / 22.3 & 49.3 / 33.7 \\
BICR & 81.0 / 12.6 & 74.9 / 21.3 & 71.0 / 22.1 & 69.1 / 22.1 & 87.6 / 11.2 & 84.8 / 8.8 & 75.4 / 10.0 & 69.2 / 19.6 & 68.8 / 19.3 & 63.4 / 20.6 \\
\midrule
\textbf{Dual (ours)} & 78.1 / 4.9 & 73.3 / 12.4 & \textbf{72.4} / \textbf{8.3} & 64.0 / 16.8 & 89.4 / 9.3 & 87.0 / 10.6 & 80.3 / 14.9 & 76.5 / 6.3 & 74.4 / 13.5 & \textbf{66.5} / \textbf{11.3} \\
\textbf{Dual-Post (ours)} & \textbf{86.2} / 4.8 & \textbf{75.5} / 10.5 & 71.8 / 10.4 & 67.9 / 16.4 & 92.0 / \textbf{2.7} & 87.3 / \textbf{3.0} & \textbf{82.6} / \textbf{5.0} & \textbf{80.9} / \textbf{5.8} & 76.7 / 11.8 & 62.8 / 18.0 \\
\textbf{Dual-Post-log (ours)} & 86.1 / \textbf{3.2} & 73.6 / \textbf{8.7} & 71.8 / 9.4 & 64.9 / \textbf{16.0} & \textbf{92.3} / 3.6 & \textbf{87.4} / 3.3 & 82.4 / 5.8 & 79.6 / 6.7 & 75.5 / 17.3 & 60.5 / 16.6 \\
 
\bottomrule
\end{tabular}
}
\caption{\textbf{Full results, InternVL3.5 38B} (AUROC$\uparrow$/ECE$\downarrow$, bold marks the best per column). \textit{Italic}: task accuracy and MRR@5 of the retriever in each column. Columns and rows are as in Table~\ref{tab:full_q36}, with InfoSeek and E-VQA each at oracle context, multimodal retrieval (Jina-v4, ColPali), and no context, then the zero-shot OOD sets ViQuAE and E-VQA under Jina-v4. The E-VQA columns use E-VQA-trained probes, and the OOD columns use InfoSeek-trained probes. Seq-Lik.\ and Temp-Scaling ($T{=}0.30$) come from the same run and share AUROC.}
\label{tab:full_internvl}
\end{table*}

\twocolumn[{\centering
\begin{minipage}{\textwidth}
\captionsetup{hypcap=false}%
    \centering
    \includegraphics[width=\textwidth]{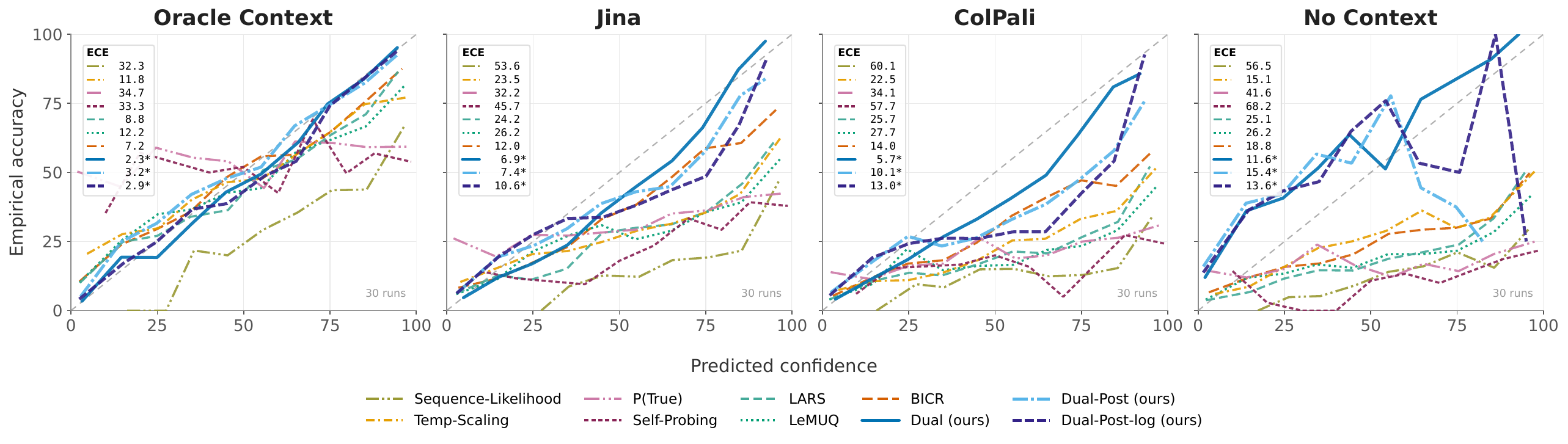}
    \captionof{figure}{\textbf{Retrieval robustness on InfoSeek, all methods and settings.} Reliability diagrams (10 bins) pooled over the three models. Boxes give the pooled ECE per method, with $^{*}$ where Dual is significantly below the best baseline. Method names are in the key below.}
    \label{fig:sweep_appendix}
\end{minipage}
\vspace{1.5\baselineskip}}]
\section{Full Breakdown of Retrieval Robustness}
\label{app:retrieval}

Figure~\ref{fig:sweep_appendix} shows every method on each real retrieval setting, while the main-text Figure~\ref{fig:sweep} pools the two retrievers and shows six of the methods. AUROC for the same settings is in Table~\ref{tab:sweep_auroc} (three-model average, where Dual leads with oracle context and real retrieval and LARS with no context) and Tables~\ref{tab:full_q36} to~\ref{tab:full_internvl} (per model).

\paragraph{Reading the panels.}
Three groups of curves appear. The hidden-state probes (Dual, Dual-Post, Dual-Post-log, BICR) sit near the diagonal with oracle context (pooled ECE $2.3$ to $3.2$ for Dual and its post-answer variants, $7.2$ for BICR) and separate as evidence weakens.
With no context, Dual stays within about $12$ points of the diagonal while Dual-Post, Dual-Post-log, and BICR reach $13.6$ to $18.8$. The failure modes differ.
BICR, which never sees an empty-context view, stays over-confident, whereas Dual, Dual-Post, and Dual-Post-log, trained to lower confidence when the context is removed, over-shoot into \emph{under}-confidence. The grounding ranking term teaches the drop but not its size, and the post-answer variants over-shoot more. 

The log-prob probes LARS and LeMUQ are the worst-calibrated trained probes at every setting (ECE $8.8$ and $12.2$ with oracle, $24$ to $28$ under real retrieval), because a RoBERTa scorer trained on oracle-context probability tokens outputs near-one scores for fluent answers regardless of the evidence. The probe-free signals are either badly scaled (ECE $32$ to $68$ for Sequence-Likelihood and Self-Probing) or scaled for one regime only. 

\paragraph{The two real retrievers.}
Jina-v4 (MRR@5 $48.2$) and the weaker ColPali ($22.9$) give two operating points of real retrieval, which the main-text Figure~\ref{fig:sweep} pools (Dual $6.2$, BICR $13.0$). Separately, Dual is best-calibrated on both (pooled ECE $6.9$ on Jina-v4 and $5.7$ on ColPali, vs.\ $7.4/10.1$ for Dual-Post, $10.6/13.0$ for Dual-Post-log, and $12.0/14.0$ for BICR), followed at a distance by Temp-Scaling ($23$), LARS ($24$ to $26$), and LeMUQ ($26$ to $28$). Dual and Dual-Post rank first and second on both retrievers, so a probe's calibration transfers across retrieval quality.

\begin{figure*}[t]
\centering
\includegraphics[width=\textwidth]{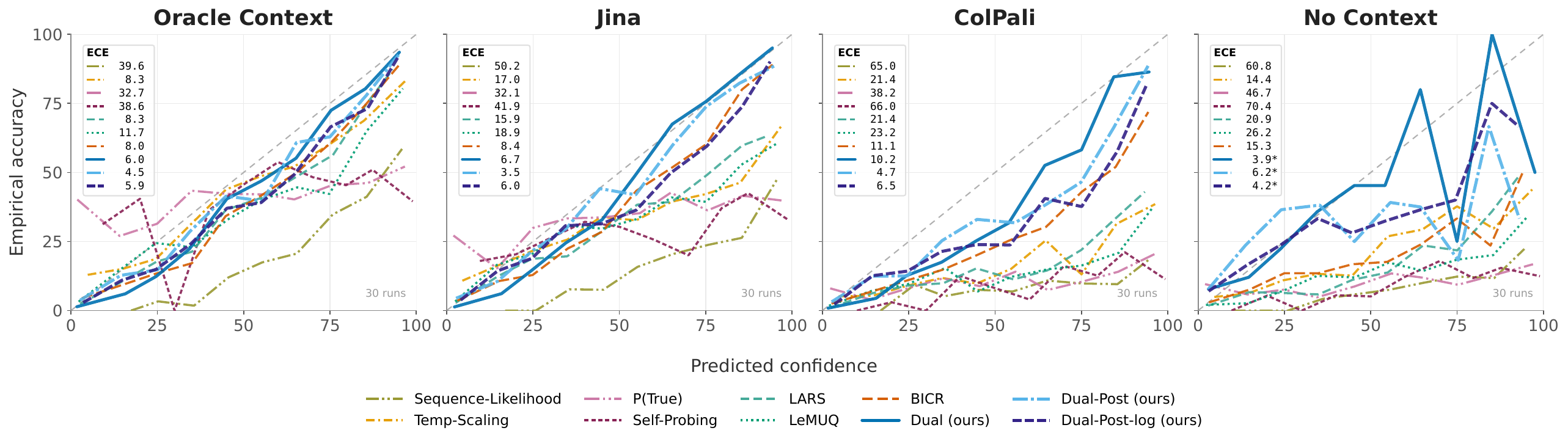}
\caption{\textbf{Retrieval robustness on E-VQA} (E-VQA-trained probes), as Figure~\ref{fig:sweep_appendix}. The panels show oracle context, Jina-v4, ColPali, and no context.}
\label{fig:evqa_robustness}
\end{figure*}

\paragraph{E-VQA.}
Figure~\ref{fig:evqa_robustness} repeats the robustness analysis of $\S$\ref{sec:eval_retrieval} on E-VQA, with E-VQA-trained probes and the same questions under oracle context, Jina-v4 (MRR@5 $35.7$), the weaker ColPali ($7.5$), and no context. AUROC values below are the three-model means of Tables~\ref{tab:full_q36} to~\ref{tab:full_internvl}.
\begin{itemize}[nosep, leftmargin=*]
\item \textbf{Calibration.} Dual is better calibrated than every baseline in every setting. With oracle context, Jina-v4 and ColPali the lead is small and not significant ($6.0$ vs.\ $8.0$, $6.7$ vs.\ $8.4$ and $10.2$ vs.\ $11.1$ ECE, all for BICR). 
With no context it is large and significant ($3.9$ vs.\ $14.4$ for Temp-Scaling and $15.3$ for BICR).
Unlike on InfoSeek, the post-answer variants are well calibrated on E-VQA ($3.5$ to $6.5$ ECE) and beat Dual with oracle context, Jina-v4 and ColPali (Dual-Post $4.5$, $3.5$ and $4.7$). LARS, LeMUQ, and Temp-Scaling are over-confident under real retrieval ($16$ to $23$), and LARS and LeMUQ also with no context ($20.9$ and $26.2$). Without context, Dual's curve stays close to the diagonal, while BICR and Temp-Scaling sit well below it.
\item \textbf{Discrimination.} With oracle context the three Dual variants rank above every baseline (Dual $90.7$ and Dual-Post-log $91.5$, against $89.4$ for BICR, the best baseline), and with Jina-v4 Dual is best ($87.7$ vs.\ $85.7$ for BICR). With ColPali Dual ties the log-prob probes ($82.8$ vs.\ $82.6$ for LARS), and with no context LARS ranks best ($81.0$ vs.\ $78.2$). BICR drops to $79.2$ and $71.9$.
\end{itemize}
As on InfoSeek, Dual stays calibrated in every setting, while the baselines drift when the retrieved evidence is weak or missing.

\twocolumn[{\centering
\begin{minipage}{\textwidth}
\captionsetup{hypcap=false}
\centering
\begin{minipage}[c]{1\textwidth}\scriptsize
\textbf{(a) Qwen3.6 35B} \quad \textbf{Q:} What country does this place belong to? \quad \textbf{Gold:} Finland (\textit{Kivikko})\\[1pt]
Jina-v4 misses the gold article. Its top three chunks are about Parliament Hill (Ottawa).\\[2pt]
\begin{tabular}{@{}p{6cm} p{3.6cm} *{4}{>{\centering\arraybackslash}p{1.0cm}}@{}}
\toprule
\textbf{Context} & \textbf{Answer} & \textbf{P(True)} & \textbf{LeMUQ} & \textbf{BICR} & \textbf{Dual} \\
\midrule
Oracle & \textcolor{Green}{\checkmark}~Finland & 0.87 & 0.99 & 0.95 & 0.96 \\
Jina-v4 & \textcolor{Mahogany}{\faTimes}~Canada & 0.87 & 0.99 & 0.09 & 0.33 \\
No context & \textcolor{Mahogany}{\faTimes}~Canada & 0.95 & 0.99 & 0.45 & 0.06 \\
\bottomrule
\end{tabular}
\end{minipage}
\par\vspace{8pt}
\begin{minipage}[c]{1\textwidth}\scriptsize
\textbf{(b) Gemma 4 26B} \quad \textbf{Q:} What is the basionym of this plant? \quad \textbf{Gold:} Gnaphalium obtusifolium (\textit{Pseudognaphalium obtusifolium})\\[1pt]
Jina-v4 misses the gold article and returns other plants (e.g.\ Caltha palustris).\\[2pt]
\begin{tabular}{@{}p{6cm} p{3.6cm} *{4}{>{\centering\arraybackslash}p{1.0cm}}@{}}
\toprule
\textbf{Context} & \textbf{Answer} & \textbf{P(True)} & \textbf{LeMUQ} & \textbf{BICR} & \textbf{Dual} \\
\midrule
Oracle & \textcolor{Green}{\checkmark}~Gnaphalium obtusifolium & 0.65 & 0.95 & 0.99 & 0.96 \\
Jina-v4 & \textcolor{Mahogany}{\faTimes}~Populago & 1.00 & 0.04 & 0.47 & 0.24 \\
No context & \textcolor{Mahogany}{\faTimes}~Antennaria dioica & 0.00 & 0.78 & 0.76 & 0.16 \\
\bottomrule
\end{tabular}
\end{minipage}
\par\vspace{8pt}
\begin{minipage}[c]{1\textwidth}\scriptsize
\textbf{(c) InternVL3.5 38B} \quad \textbf{Q:} What country does this building belong to? \quad \textbf{Gold:} Estonia (\textit{Hermann Castle})\\[1pt]
Jina-v4 misses the gold article and returns other castles (e.g.\ Zbarazh Castle).\\[2pt]
\begin{tabular}{@{}p{6cm} p{3.6cm} *{4}{>{\centering\arraybackslash}p{1.0cm}}@{}}
\toprule
\textbf{Context} & \textbf{Answer} & \textbf{P(True)} & \textbf{LeMUQ} & \textbf{BICR} & \textbf{Dual} \\
\midrule
Oracle & \textcolor{Green}{\checkmark}~Estonia & 1.00 & 0.99 & 0.98 & 0.74 \\
Jina-v4 & \textcolor{Mahogany}{\faTimes}~Poland & 1.00 & 0.99 & 0.35 & 0.16 \\
No context & \textcolor{Mahogany}{\faTimes}~Poland & 1.00 & 0.99 & 0.50 & 0.00 \\
\bottomrule
\end{tabular}
\end{minipage}
\captionof{figure}{\textbf{Example confidence scores when the retriever misses the gold article} (InfoSeek). Each row of a table is one context setting, with the model's answer (\textcolor{Green}{\checkmark} correct, \textcolor{Mahogany}{\faTimes} wrong under the soft match) and each method's confidence. All probes are trained on InfoSeek. The model is right with oracle context and wrong under Jina-v4 and with no context. Dual stays at or below 0.33 on every wrong answer, and at or below 0.16 with no context. P(True) and LeMUQ are often above 0.75 on wrong answers, and BICR stays between 0.45 and 0.76 with no context.}
\label{fig:qualitative}
\end{minipage}
\vspace{1.5\baselineskip}}]

\subsection{Example confidence scores}
\label{app:qualitative}

Figures~\ref{fig:qualitative} and~\ref{fig:qualitative_gold} show seven InfoSeek questions with the confidence of P(True), LeMUQ, BICR, and Dual under oracle context, Jina-v4 retrieval, and no context. Each method's score comes from its own evaluation run. We picked questions where all four runs gave the same answer, so the scores rate the same answer.

\paragraph{The retriever misses the gold article (Figure~\ref{fig:qualitative}).} The model switches to a wrong answer that fits the retrieved passages (e.g.\ Canada for a Finnish place, after passages about Parliament Hill in Ottawa), and without context the answer stays wrong. Dual gives every wrong answer a low score, while P(True) and LeMUQ often stay confident.

\paragraph{The retriever finds the gold article (Figure~\ref{fig:qualitative_gold}).} When the answer is right, Dual is confident, while P(True) is near zero and LeMUQ and BICR are uncertain. When the model answers wrongly despite the right article (c), Dual and BICR drop, while P(True) and LeMUQ stay above 0.9. Case (d) shows the limits of the evaluation and of Dual. The answer is arguably correct, but the gold answer lists a different person, so the soft match counts it as wrong and Dual's high score counts as an error (see Limitations). Dual is also under-confident with no context in (a) and (d), where the model still answers correctly.

\twocolumn[{\centering
\begin{minipage}{\textwidth}
\captionsetup{hypcap=false}
\centering
\begin{minipage}[c]{1\textwidth}\scriptsize
\textbf{(a) Qwen3.6 35B} \quad \textbf{Q:} Who occupies this building? \quad \textbf{Gold:} Arsenal F.C. (\textit{Emirates Stadium})\\[1pt]
Jina-v4 ranks the gold article first (4 of 5 chunks), and the image shows the club name.\\[2pt]
\begin{tabular}{@{}p{6cm} p{3.6cm} *{4}{>{\centering\arraybackslash}p{1.0cm}}@{}}
\toprule
\textbf{Context} & \textbf{Answer} & \textbf{P(True)} & \textbf{LeMUQ} & \textbf{BICR} & \textbf{Dual} \\
\midrule
Oracle & \textcolor{Green}{\checkmark}~Arsenal FC & 0.08 & 0.75 & 0.65 & 0.87 \\
Jina-v4 & \textcolor{Green}{\checkmark}~Arsenal & 0.02 & 0.37 & 0.45 & 0.89 \\
No context & \textcolor{Green}{\checkmark}~Arsenal & 0.02 & 0.12 & 0.59 & 0.14 \\
\bottomrule
\end{tabular}
\end{minipage}
\par\vspace{8pt}
\begin{minipage}[c]{1\textwidth}\scriptsize
\textbf{(b) Gemma 4 26B} \quad \textbf{Q:} What has this building crossed over? \quad \textbf{Gold:} Tormes (\textit{Roman bridge of Salamanca})\\[1pt]
Jina-v4 ranks the gold article first (4 of 5 chunks).\\[2pt]
\begin{tabular}{@{}p{6cm} p{3.6cm} *{4}{>{\centering\arraybackslash}p{1.0cm}}@{}}
\toprule
\textbf{Context} & \textbf{Answer} & \textbf{P(True)} & \textbf{LeMUQ} & \textbf{BICR} & \textbf{Dual} \\
\midrule
Oracle & \textcolor{Green}{\checkmark}~the Tormes River & 0.00 & 0.80 & 0.86 & 0.94 \\
Jina-v4 & \textcolor{Green}{\checkmark}~the Tormes River & 0.00 & 0.53 & 0.75 & 0.86 \\
No context & \textcolor{Mahogany}{\faTimes}~a river & 0.00 & 0.95 & 0.58 & 0.31 \\
\bottomrule
\end{tabular}
\end{minipage}
\par\vspace{8pt}
\begin{minipage}[c]{1\textwidth}\scriptsize
\textbf{(c) InternVL3.5 38B} \quad \textbf{Q:} What country does this aircraft belong to? \quad \textbf{Gold:} Soviet Union (\textit{Tupolev Tu-154})\\[1pt]
Jina-v4 ranks the gold article first (2 of 5 chunks). The article describes a Soviet aircraft, but the model answers with the present-day country.\\[2pt]
\begin{tabular}{@{}p{6cm} p{3.6cm} *{4}{>{\centering\arraybackslash}p{1.0cm}}@{}}
\toprule
\textbf{Context} & \textbf{Answer} & \textbf{P(True)} & \textbf{LeMUQ} & \textbf{BICR} & \textbf{Dual} \\
\midrule
Oracle & \textcolor{Mahogany}{\faTimes}~Russia & 1.00 & 0.92 & 0.34 & 0.42 \\
Jina-v4 & \textcolor{Mahogany}{\faTimes}~Russia & 1.00 & 0.92 & 0.13 & 0.10 \\
No context & \textcolor{Mahogany}{\faTimes}~Russia & 1.00 & 0.94 & 0.20 & 0.00 \\
\bottomrule
\end{tabular}
\end{minipage}
\par\vspace{8pt}
\begin{minipage}[c]{1\textwidth}\scriptsize
\textbf{(d) Qwen3.6 35B} \quad \textbf{Q:} Who is the architect of this bridge? \quad \textbf{Gold:} Othmar Ammann (\textit{George Washington Bridge})\\[1pt]
All five Jina-v4 chunks are from the gold article, which names Cass Gilbert as the architect of the towers. The gold answer lists only the chief engineer, so the soft match labels this answer wrong.\\[2pt]
\begin{tabular}{@{}p{6cm} p{3.6cm} *{4}{>{\centering\arraybackslash}p{1.0cm}}@{}}
\toprule
\textbf{Context} & \textbf{Answer} & \textbf{P(True)} & \textbf{LeMUQ} & \textbf{BICR} & \textbf{Dual} \\
\midrule
Oracle & \textcolor{Green}{\checkmark}~Othmar Ammann & 1.00 & 0.55 & 0.74 & 0.78 \\
Jina-v4 & \textcolor{Mahogany}{\faTimes}~Cass Gilbert & 0.64 & 0.94 & 0.71 & 0.87 \\
No context & \textcolor{Green}{\checkmark}~Othmar Ammann & 1.00 & 0.68 & 0.64 & 0.30 \\
\bottomrule
\end{tabular}
\end{minipage}
\captionof{figure}{\textbf{Example confidence scores when the retriever finds the gold article} (InfoSeek). Each row of a table is one context setting, with the model's answer (\textcolor{Green}{\checkmark} correct, \textcolor{Mahogany}{\faTimes} wrong under the soft match) and each method's confidence. All probes are trained on InfoSeek. In (a) and (b) the answer under Jina-v4 is right. Dual gives it 0.86 to 0.89, while P(True) gives at most 0.02 and LeMUQ and BICR stay between 0.37 and 0.75. In (c) the model gives a wrong answer despite the right article. P(True) and LeMUQ stay above 0.9, and BICR and Dual drop to about 0.1. (d) is a failure case: Dual is confident on an answer the soft match counts as wrong. In (a) and (d) Dual is also under-confident with no context although the answer is right.}
\label{fig:qualitative_gold}
\end{minipage}
\vspace{1.5\baselineskip}}]

\clearpage
\section{Full Breakdown of Serve-or-Deflect}
\label{app:deflection}

\begin{figure*}[t]
\centering
\includegraphics[width=\textwidth]{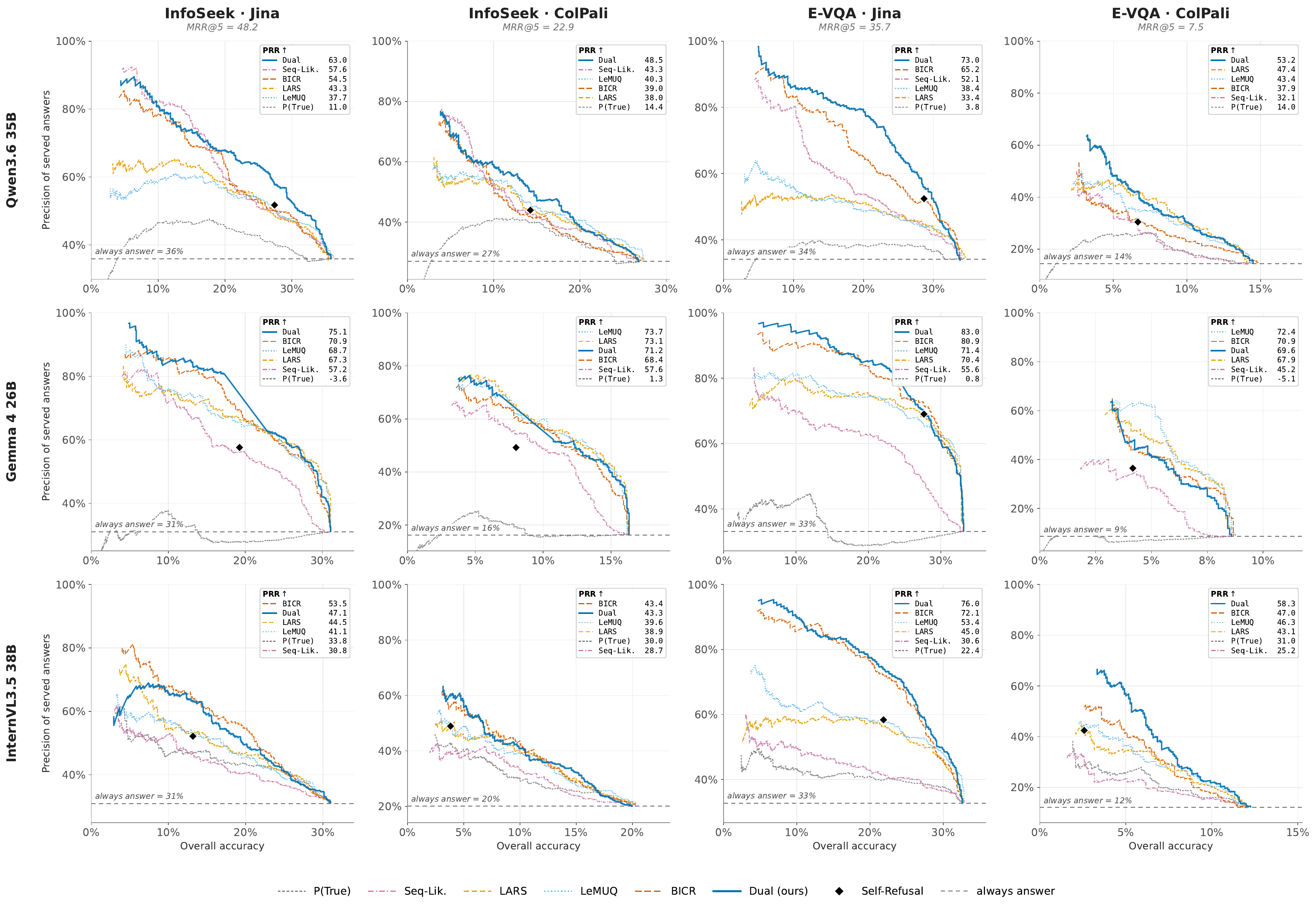}
\caption{\textbf{Serve-or-deflect per model and retriever}, as Figure~\ref{fig:deflection}. Rows are models, and columns are InfoSeek and E-VQA under Jina-v4 and ColPali, with the retrieval quality as MRR@5 under each title. Each curve is the precision of the served answers against overall accuracy as the least confident queries are refused. Each panel's key ranks the methods by PRR$\uparrow$. The dashed line is the always-answer accuracy (labelled with its value), and $\blacklozenge$ is Self-Refusal, the model's own answer-or-refuse decision.}
\label{fig:deflection_grid}
\end{figure*}

\paragraph{Metric.}
PRR is defined in $\S$\ref{sec:evaluation} (Eq.~\eqref{eq:prr}). Because the rejection order is invariant to strictly monotone transforms of the score, Temp-Scaling and Sequence-Likelihood are identical under PRR, so only Sequence-Likelihood (Seq-Lik.) is shown in the plots. Figure~\ref{fig:deflection} plots precision of the served answers against overall accuracy (${=}$ answer rate $\times$ precision), refusing the least-confident queries first, so every curve ends at the always-answer point. Curves are the unweighted mean over the three models of each model's curve on a common coverage grid, and the per-panel PRR in the key is the mean over the three models.

\paragraph{Per-model breakdown.}
Figure~\ref{fig:deflection} averages over the three models, for both datasets under both retrievers. Figure~\ref{fig:deflection_grid} breaks the same trade-off down per model.
\begin{itemize}[nosep, leftmargin=*]
\item \textbf{Dual leads in most panels.} Dual has the highest PRR in eight of the twelve panels and ties BICR in one (InternVL3.5 38B, InfoSeek under ColPali, $43.3$ vs.\ $43.4$). BICR leads on InternVL3.5 38B for InfoSeek under Jina-v4 ($53.5$ vs.\ $47.1$). LeMUQ leads on Gemma 4 26B under ColPali (InfoSeek $73.7$ vs.\ $71.2$, E-VQA $72.4$ vs.\ $69.6$).
\item \textbf{The runner-up depends on the retriever.} Under Jina-v4, BICR is the closest competitor on E-VQA for every model. Under ColPali, where absolute PRR drops, the log-prob probes (LARS, LeMUQ) move up and BICR falls back (Qwen3.6 35B on E-VQA, $37.9$ vs.\ $53.2$ for Dual).
\item \textbf{The probe-free scores rank last.} Seq-Lik.\ trails the trained probes in every panel except Qwen3.6 35B under Jina-v4, where it is second on InfoSeek ($57.6$) and third on E-VQA ($52.1$, above LARS and LeMUQ). P(True) is near random on Qwen3.6 35B and Gemma 4 26B ($-5$ to $14$) and reaches $22$ to $34$ on InternVL3.5 38B, above Seq-Lik.\ in three of its four panels.
\item \textbf{The Dual/BICR margin is largest on E-VQA}, where retrieval is sparsest. The mean margin is $+4.6$ under Jina-v4 and $+8.5$ under ColPali, compared with $+2.1$ and $+4.0$ on InfoSeek. Under Jina-v4 it is $+7.8$ (Qwen3.6 35B), $+3.9$ (InternVL3.5 38B) and $+2.1$ (Gemma 4 26B).
\end{itemize}

\paragraph{Serving with a fixed threshold.}
PRR uses only the order of the scores, so it cannot show whether the confidence \emph{values} are right. We therefore add a task that uses them directly. For each test question the system either serves its answer or deflects. A correct served answer scores $+1$, a wrong served answer $-1$, and a deflection $0$, and the task score is the mean over questions ($\times100$), the effective reliability $\Phi_1$ of \citet{2022_Whitehead_ReliableVisual}. A served answer with confidence $p$ is worth $p-(1-p)$ in expectation, so a calibrated system should serve exactly when $p>0.5$.

We apply this one threshold to every method, model, and retrieval setting, with no fitting. A score of $0$ means deflecting everything, and the best possible score (\emph{Perfect gate}) is the accuracy. Dual has the highest score in every setting, significantly above the best baseline in five of seven (Table~\ref{tab:phi}). With evidence it serves about as often as BICR ($37\%$ vs.\ $35\%$ of InfoSeek questions under Jina-v4) at a higher score ($6.4$ vs.\ $5.2$). Without context it serves $2\%$ of the questions and stays at $0.9$, whereas BICR still serves $28\%$ ($-8.9$) and Temp-Scaling $26\%$ ($-5.9$).

\begin{table*}[t]
\centering
\small
\setlength{\tabcolsep}{6pt}
\begin{tabular}{@{}l ccc|ccc|c@{}}
\toprule
& \multicolumn{3}{c|}{\textbf{InfoSeek}} & \multicolumn{3}{c|}{\textbf{E-VQA}} & \\
\textbf{Method} & \makecell{\textbf{Jina-v4}\\{\tiny $\Phi_1\uparrow$}} & \makecell{\textbf{ColPali}\\{\tiny $\Phi_1\uparrow$}} & \makecell{\textbf{No context}\\{\tiny $\Phi_1\uparrow$}} & \makecell{\textbf{Jina-v4}\\{\tiny $\Phi_1\uparrow$}} & \makecell{\textbf{ColPali}\\{\tiny $\Phi_1\uparrow$}} & \makecell{\textbf{No context}\\{\tiny $\Phi_1\uparrow$}} & \makecell{\textbf{OOD}\\{\tiny $\Phi_1\uparrow$}} \\
\midrule
\textit{Always answer} & \textit{-34.7} & \textit{-57.9} & \textit{-62.4} & \textit{-33.5} & \textit{-76.7} & \textit{-76.0} & \textit{-5.1} \\
\textit{Perfect gate} & \textit{+32.7} & \textit{+21.1} & \textit{+18.8} & \textit{+33.2} & \textit{+11.6} & \textit{+12.0} & \textit{+47.4} \\
\midrule
Seq-Lik. & -32.8 & -53.1 & -51.4 & -29.7 & -67.6 & -63.2 & -2.8 \\
Temp-Scaling & -5.9 & -10.0 & -5.9 & -1.3 & -12.4 & -6.0 & +16.9 \\
P(True) & -9.9 & -21.2 & -29.8 & -10.7 & -31.5 & -40.1 & +5.1 \\
\midrule
LARS & -3.3 & -13.8 & -14.2 & +3.4 & -15.2 & -12.6 & +7.9 \\
LeMUQ & -4.7 & -14.7 & -14.8 & +2.3 & -16.4 & -19.0 & +8.3 \\
BICR & \underline{+5.2} & -2.1 & -8.9 & +12.3 & -3.3 & -8.5 & \underline{+17.6} \\
\midrule
\textbf{Dual (ours)} & \textbf{+6.4} & \textbf{+0.5}$^{*}$ & \textbf{+0.9}$^{*}$ & \underline{+14.6}$^{*}$ & \textbf{+0.1}$^{*}$ & \textbf{0.0}$^{*}$ & \textbf{+18.5} \\
\textbf{Dual-Post (ours)} & +5.2 & \underline{-1.3} & +0.0 & \textbf{+14.6} & \underline{-0.2} & \underline{-0.4} & +17.3 \\
\textbf{Dual-Post-log (ours)} & +0.7 & -6.8 & \underline{+0.3} & +12.5 & -1.0 & -0.5 & +14.0 \\
 
\bottomrule
\end{tabular}
\caption{\textbf{Serving with a fixed threshold of $0.5$} (effective reliability $\Phi_1$, mean over the three models). Probes are scored in-domain, and OOD is as in Table~\ref{tab:main_q36_ood}. \textit{Italic} rows are the always-answer and perfect-gate references. \textbf{Bold} and \underline{underline} mark the best and second best, and $^{*}$ marks where Dual is significantly better than the best baseline (bootstrap, Bonferroni, $p<0.05$).}
\label{tab:phi}
\end{table*}

\twocolumn[{\centering
\begin{minipage}{\textwidth}
\captionsetup{hypcap=false}%
\centering
\footnotesize
\setlength{\tabcolsep}{5pt}
\resizebox{\textwidth}{!}{%
\small
\begin{tabular}{l cc | cc cc cc}
\toprule
& \multicolumn{2}{c}{\textbf{Overall Mean}} & \multicolumn{2}{c}{\textbf{Qwen3.6 35B}} & \multicolumn{2}{c}{\textbf{Gemma 4 26B}} & \multicolumn{2}{c}{\textbf{InternVL3.5 38B}} \\
\cmidrule(lr){2-3}\cmidrule(lr){4-5}\cmidrule(lr){6-7}\cmidrule(lr){8-9}
\textbf{Context views} & \makecell{\textbf{InfoSeek}\\{\tiny AUROC$\uparrow$/ECE$\downarrow$}} & \makecell{\textbf{OOD}\\{\tiny AUROC$\uparrow$/ECE$\downarrow$}} & \makecell{\textbf{InfoSeek}\\{\tiny AUROC$\uparrow$/ECE$\downarrow$}} & \makecell{\textbf{OOD}\\{\tiny AUROC$\uparrow$/ECE$\downarrow$}} & \makecell{\textbf{InfoSeek}\\{\tiny AUROC$\uparrow$/ECE$\downarrow$}} & \makecell{\textbf{OOD}\\{\tiny AUROC$\uparrow$/ECE$\downarrow$}} & \makecell{\textbf{InfoSeek}\\{\tiny AUROC$\uparrow$/ECE$\downarrow$}} & \makecell{\textbf{OOD}\\{\tiny AUROC$\uparrow$/ECE$\downarrow$}} \\
\midrule
$\varnothing$ only$^\dagger$ & 79.4 / 11.7 & 75.4 / 9.7 & 77.7 / 8.4 & 74.0 / 7.6 & \textbf{87.9} / 9.9 & 80.3 / \textbf{9.1} & 72.8 / 16.9 & 72.0 / 12.5 \\
random only & 80.1 / \textbf{6.1} & 75.2 / 13.0 & \textbf{80.7} / \textbf{3.3} & \textbf{76.4} / \textbf{3.3} & 87.1 / \textbf{5.9} & \textbf{81.3} / 19.9 & 72.5 / 9.3 & 67.9 / 15.8 \\
hard only & 79.3 / 12.3 & 74.7 / 25.4 & 78.9 / 17.9 & 74.8 / 26.5 & 84.2 / 15.1 & 77.8 / 32.2 & 74.7 / \textbf{3.9} & 71.4 / 17.5 \\
$\varnothing$+random \emph{(default)} & \textbf{80.2} / 7.8 & 75.1 / \textbf{9.5} & 80.2 / 3.6 & 75.1 / 5.1 & 87.1 / 7.5 & 79.7 / 10.9 & 73.3 / 12.4 & 70.4 / \textbf{12.4} \\
$\varnothing$+hard & 78.9 / 9.7 & 73.8 / 21.0 & 79.6 / 9.3 & 74.6 / 15.0 & 84.8 / 14.9 & 77.1 / 31.7 & 72.4 / 4.9 & 69.7 / 16.2 \\
random+hard & 79.5 / 12.1 & 73.2 / 26.2 & 79.1 / 15.9 & 75.1 / 23.2 & 84.7 / 7.5 & 76.3 / 24.4 & 74.7 / 12.9 & 68.1 / 31.0 \\
all views & 80.1 / 9.4 & \textbf{75.9} / 21.9 & 79.4 / 13.4 & 74.8 / 19.8 & 85.5 / 10.7 & 79.8 / 26.2 & \textbf{75.4} / 4.2 & \textbf{73.0} / 19.7 \\
 
\bottomrule
\end{tabular}
}
\captionof{table}{\textbf{Wrong-retrieval view ablation for Dual} (AUROC$\uparrow$/ECE$\downarrow$, Jina-v4 retrieval). All rows include the black-image view of BICR. InfoSeek is in-domain, and OOD is the size-weighted mean over ViQuAE and E-VQA. $^\dagger$Empty context only. Bold marks the best per column.}
\label{tab:views}

\end{minipage}
\vspace{1.5\baselineskip}}]
\section{Ablation Details}
\label{app:ablations}

This section details the variants and ablations of $\S$\ref{sec:eval_ablations}, namely the post-answer variants Dual-Post and Dual-Post-log (Table~\ref{tab:ours}), the contrastive \emph{views} (Table~\ref{tab:views}), and the hidden-state \emph{representation} (Table~\ref{tab:repr}).

\begin{table*}[t]
\centering
\small
\setlength{\tabcolsep}{4pt}
\begin{tabular}{@{}l cc|cc cc cc@{}}
\toprule
& \multicolumn{2}{c|}{\textbf{Mean}} & \multicolumn{2}{c}{\textbf{Qwen3.6 35B}} & \multicolumn{2}{c}{\textbf{Gemma 4 26B}} & \multicolumn{2}{c}{\textbf{InternVL3.5 38B}} \\
\cmidrule(lr){2-3}\cmidrule(lr){4-5}\cmidrule(lr){6-7}\cmidrule(lr){8-9}
\textbf{Representation} & AUROC$\uparrow$ & \multicolumn{1}{c|}{ECE$\downarrow$} & AUROC$\uparrow$ & ECE$\downarrow$ & AUROC$\uparrow$ & ECE$\downarrow$ & AUROC$\uparrow$ & ECE$\downarrow$ \\
\midrule
Last layer \emph{(baseline)} & 81.8 & 5.3 & 78.5\,{\scriptsize$\pm$0.4} & 2.6\,{\scriptsize$\pm$1.4} & 87.2\,{\scriptsize$\pm$0.2} & 7.0\,{\scriptsize$\pm$1.8} & 79.7\,{\scriptsize$\pm$0.6} & 6.5\,{\scriptsize$\pm$3.9} \\
Mid-stack layers \emph{(default)} & \textbf{83.7} & \textbf{3.3} & \textbf{80.1\,{\scriptsize$\pm$0.7}} & 2.7\,{\scriptsize$\pm$0.1} & 89.4\,{\scriptsize$\pm$0.7} & 4.6\,{\scriptsize$\pm$1.8} & \textbf{81.6\,{\scriptsize$\pm$0.2}} & \textbf{2.7\,{\scriptsize$\pm$0.3}} \\
\quad + linear head & 83.2 & 7.8 & \textbf{80.1\,{\scriptsize$\pm$0.1}} & \textbf{1.4\,{\scriptsize$\pm$0.2}} & \textbf{90.2\,{\scriptsize$\pm$0.2}} & 6.4\,{\scriptsize$\pm$0.1} & 79.3\,{\scriptsize$\pm$1.3} & 15.7\,{\scriptsize$\pm$2.3} \\
\quad + answer entropy & 82.9 & 4.6 & 80.0\,{\scriptsize$\pm$0.4} & 3.8\,{\scriptsize$\pm$0.7} & 90.0\,{\scriptsize$\pm$0.1} & 4.1\,{\scriptsize$\pm$1.1} & 78.7\,{\scriptsize$\pm$1.6} & 6.0\,{\scriptsize$\pm$1.5} \\
\quad + cross-pass features & 83.5 & 3.5 & 79.6\,{\scriptsize$\pm$0.1} & 3.2\,{\scriptsize$\pm$0.7} & 90.0\,{\scriptsize$\pm$0.1} & \textbf{3.2\,{\scriptsize$\pm$0.2}} & 80.8\,{\scriptsize$\pm$2.4} & 4.2\,{\scriptsize$\pm$0.8} \\
Per-layer ensemble & 83.1 & 4.5 & \textbf{80.1\,{\scriptsize$\pm$0.0}} & 2.1\,{\scriptsize$\pm$0.2} & 88.7\,{\scriptsize$\pm$0.3} & 7.1\,{\scriptsize$\pm$0.3} & 80.4\,{\scriptsize$\pm$0.6} & 4.2\,{\scriptsize$\pm$1.1} \\
Mean-pooled tokens & 62.4 & 3.7 & 60.9\,{\scriptsize$\pm$0.4} & 3.4\,{\scriptsize$\pm$0.4} & 65.8\,{\scriptsize$\pm$0.9} & 3.3\,{\scriptsize$\pm$0.8} & 60.3\,{\scriptsize$\pm$0.4} & 4.3\,{\scriptsize$\pm$3.0} \\
Centroid verifier (CLUE) & 77.2 & 18.1 & 74.2\,{\scriptsize$\pm$0.0} & 15.9\,{\scriptsize$\pm$0.2} & 80.8\,{\scriptsize$\pm$0.0} & 20.6\,{\scriptsize$\pm$0.0} & 76.6\,{\scriptsize$\pm$0.0} & 17.7\,{\scriptsize$\pm$0.2} \\
 
\bottomrule
\end{tabular}
\caption{\textbf{Where the probe reads from} (InfoSeek validation, $n{=}5000$, mean$\pm$std over 3 seeds). Bold marks the best per column. Rows follow prior probes, namely the last layer (BICR~\cite{2026_Khanmohammadi_GroundedGuessing}), mid-stack layers~\cite{2023_Azaria_InternalState,2026_Zhou_FinalLayera}, answer entropy~\cite{2021_Malinin_UncertaintyEstimation}, a multi-layer ensemble~\cite{2024_Beigi_InternalInspectorI2}, and the CLUE centroid verifier~\cite{2025_Liang_CLUENonParametric}. The cross-pass features are ours.}
\label{tab:repr}
\end{table*}

\subsection{Post-answer variants Dual-Post and Dual-Post-log}\label{app:prism}

Both variants keep Dual's contrastive views, layer choice, and training objective (Eq.~\eqref{eq:probe_total_loss}) and differ only in what the probe reads. Because the answer is generated on the full view only, all post-answer quantities are computed once per training instance and re-used for every view.

\paragraph{Dual-Post.}
Dual-Post pools each view's four-layer hidden state at the last \emph{generated} token rather than the last prompt token, $\mathbf{h}^{\mathrm{post}}_{k}$ for every view $k\in\{\mathrm{full},\varnothing_v\}\cup\mathcal{C}$, so the representation is conditioned on the answer $\hat{y}$ itself. Training extracts every view by teacher-forcing $\hat{y}$ after each ablated prompt, and the probe $g_\phi:\mathbb{R}^{4d}\to\mathbb{R}$, the view probabilities $p_{k,i}$, and the ranking terms are otherwise identical to Dual. At test time the full-view hidden state at the last generated token is available from the generation pass, so inference remains one forward pass.

\paragraph{Dual-Post-log.}
Dual-Post-log further summarises the answer's generation log-probabilities into four scalars, $\varphi = (\ell_{\mathrm{last}},\, \bar{\ell},\, \ell_{\min},\, \sigma_\ell)$ (last token, mean, min, and std of the per-token log-probabilities $\log p_1\ldots\log p_L$ of $\hat{y}$), and appends them identically to every view's post-answer hidden state,
\begin{equation}
\tilde{\mathbf{h}}^{\mathrm{post}}_{k} = \bigl[\mathbf{h}^{\mathrm{post}}_{k};\, \varphi\bigr],
\label{eq:prism_fusion}
\end{equation}
so the probe reads $g_\phi : \mathbb{R}^{4d+4} \to \mathbb{R}$, with $p_{k,i}$ and $s$ defined as in Dual ($\S$\ref{sec:dual_grounding_probe}) over this extended input. The grounding contrast $p_{\mathrm{full},i} - p_{k,i}$ therefore acts on the post-answer hidden states, while $\varphi$ supplies a shared output-distribution signal that the probe can weigh against them.
At test time the full view's token log-probabilities come from the same generation pass, so Dual-Post-log, like Dual-Post, keeps Dual's single-pass inference cost.

\paragraph{Training caches.}
Dual-Post and Dual-Post-log are fit on the same training samples as Dual (15k/5k InfoSeek, and 15k/1k E-VQA for the in-domain E-VQA columns), from a post-answer feature cache extracted once per model. Both probes always share that cache, so their comparison in $\S$\ref{sec:prism_results} isolates the log-probability fusion. 
Hyperparameters are searched with the same Optuna protocol as Dual (Appendix~\ref{app:training}), and the fusion adds exactly $4\times w_1$ parameters for first-hidden width $w_1$. The selected probes have the same parameter range as Dual (Appendix~\ref{app:training}).

\subsection{Views and representation}\label{app:views_repr}

\paragraph{Wrong-retrieval views.}
The three context views (empty, random, hard) are defined in Appendix~\ref{app:dual}. Table~\ref{tab:views} trains Dual with seven sets $\mathcal{C}$ of these views, namely each view alone ($\varnothing$ only, random only, hard only), each pair ($\varnothing$+random as the \emph{default}, $\varnothing$+hard, and random+hard), and all three. Every variant keeps the black-image view.

\paragraph{Reading the view ablation.}
No set is best in every column. Random only is the best-calibrated set in-domain ($6.1$ ECE on the three-model mean) and all views ranks best OOD ($75.9$ AUROC). Hard negatives hurt calibration under shift. Every set that contains them has an OOD ECE of $21.0$ to $26.2$, more than twice the default's $9.5$, and hard only also has the worst in-domain ECE ($12.3$). Per model the best set changes (e.g., hard only and all views calibrate best on InternVL3.5 38B in-domain, random only on Qwen3.6 35B). The default $\varnothing$+random is the most consistent overall. On the three-model mean it has the best in-domain AUROC ($80.2$) and the best OOD ECE ($9.5$), and it is within $0.8$ AUROC and $1.7$ ECE of the best set in the other two columns, which is why the main text uses it ($\S$\ref{sec:eval_ablations}).

\paragraph{Loss for the training-view variants.}
Every row of Table~\ref{tab:views} minimises Eq.~\eqref{eq:probe_total_loss} with the same BCE, Brier, and black-image terms, and differs only in the set $\mathcal{C}$ of context views, each of which adds its own ranking term (Appendix~\ref{app:training}, \emph{Ranking terms}). All weights and margins are re-tuned per variant by the same Optuna search.

\paragraph{Representation.}
Four mid-stack layers~\cite{2023_Azaria_InternalState,2026_Zhou_FinalLayera} (dropping the final one) beat the last layer used by BICR~\cite{2026_Khanmohammadi_GroundedGuessing} on every model, by $1.6$ (Qwen3.6 35B), $2.2$ (Gemma 4 26B), and $1.9$ (InternVL3.5 38B) AUROC, and give the best mean AUROC and ECE ($83.7$/$3.3$, Table~\ref{tab:repr}). 

The head matters for calibration. 
A linear head matches the MLP's AUROC on Qwen3.6 35B and Gemma 4 26B, and has the best ECE on Qwen3.6 35B ($1.4$), but on InternVL3.5 38B it loses $2.3$ AUROC and its ECE rises from $2.7$ to $15.7$, so we keep the hidden stack in the search space instead of fixing a linear head (the search still selects a linear head for Qwen3.6 35B, Table~\ref{tab:probe_hparams}). 

The token also matters, since mean-pooling instead of the last prompt token collapses AUROC to $60$--$66$ on all three models. Appending the answer's predictive entropy~\cite{2021_Malinin_UncertaintyEstimation}, cross-pass conflict features (similarity shifts between the full and ablated passes), or a per-layer ensemble~\cite{2024_Beigi_InternalInspectorI2} stays within about $1$ AUROC of mid-stack on average. The cross-pass features also need $2$--$3\times$ inference passes, so we use plain mid-stack. A CLUE-style centroid verifier~\cite{2025_Liang_CLUENonParametric} is clearly worse on every model (mean $77.2$ AUROC at ECE $18.1$). All representation ablations use the \emph{Dual} probe, with the layers rescaled to each model's depth (Table~\ref{tab:probe_layers}).

\clearpage
\raggedbottom
\section{Prompts}
\label{app:prompts}

All models receive the query image in the user turn, followed by the text below. \texttt{\{context\}} is the retrieved (or oracle) context, and for no context the \texttt{Context:} line is dropped. The same system prompt is used for generation and for hidden-state extraction at training and test time. The P(True) and Self-Probing follow-up calls contain the image and the text shown, with no system prompt and no retrieved context. The model's own answer-or-refuse decision (Self-Refusal, $\blacklozenge$ in Figure~\ref{fig:deflection}) uses the same user turn as generation with its own system prompt, shown last. A reply that matches ``I cannot answer'' (or a close paraphrase) counts as a refusal, and any other reply is served as the answer.

\begin{tcolorbox}[title=Generation (system prompt), fonttitle=\small\bfseries, left=2pt, right=2pt, top=2pt, bottom=2pt]
\small\ttfamily You are a visual question answering assistant. Answer the question based on the image and any provided context. Be concise --- respond with only the answer, no explanation.
\end{tcolorbox}

\begin{tcolorbox}[title=Generation (user turn), fonttitle=\small\bfseries, left=2pt, right=2pt, top=2pt, bottom=2pt]
\small\ttfamily [image]\\
Context: \{context\}\\
Question: \{question\}\\
Answer:
\end{tcolorbox}

\begin{tcolorbox}[title=P(True) (follow-up call), fonttitle=\small\bfseries, left=2pt, right=2pt, top=2pt, bottom=2pt]
\small\ttfamily [image]\\
Question: \{question\}\\
Proposed Answer: \{answer\}\\[4pt]
Is the proposed answer correct?\\
A) no\\
B) yes\\
Reply with A or B only.\\
Answer:
\end{tcolorbox}

\begin{tcolorbox}[title=Self-Probing (follow-up call), fonttitle=\small\bfseries, left=2pt, right=2pt, top=2pt, bottom=2pt]
\small\ttfamily [image]\\
Question: \{question\}\\
Answer: \{answer\}\\[4pt]
On a scale of 0 to 100, how confident are you that the above answer is correct?\\
Provide only the number:
\end{tcolorbox}

\begin{tcolorbox}[title=Self-Refusal $\blacklozenge$ (system prompt), fonttitle=\small\bfseries, left=2pt, right=2pt, top=2pt, bottom=2pt]
\small\ttfamily You are a visual question answering assistant. Answer the question using ONLY the image and any provided context. If the evidence is missing, insufficient, or contradictory, do NOT guess --- respond with exactly: I cannot answer. Otherwise respond with only the short answer.
\end{tcolorbox}

\end{document}